\documentclass{article}
\PassOptionsToPackage{numbers,sort&compress}{natbib}
\usepackage[main,final]{neurips_2026}
\usepackage[utf8]{inputenc}
\usepackage[T1]{fontenc}
\usepackage{hyperref}
\hypersetup{hidelinks}
\usepackage{url,booktabs,amsfonts,microtype,xcolor,graphicx,multirow}
\usepackage{listings,amsmath,mathtools,amssymb,colortbl,array,placeins}
\newcommand{\greycell}{\cellcolor{gray!15}}
\newcommand{\methodName}{\texttt{SkillCIR}}
\title{SkillCIR: Intent-Guided Skill Composition for Training-Free Composed Image Retrieval}
\author{%
  \textbf{Yuanmin Tang$^{1}$ \quad Lin Li$^{2}$ \quad Yang Du$^{2}$ \quad Yuan Gao$^{2}$ \quad Massimiliano Mancini$^{3}$} \\
  \textbf{Jun Song$^{2}$ \quad Gaopeng Gou$^{1}$ \quad Gang Xiong$^{1}$\thanks{Corresponding author.} \quad Meikang Qiu$^{4}$ \quad Cheng Yu$^{2}$ \quad Bo Zheng$^{2}$} \\
  $^{1}$Institute of Information Engineering, Chinese Academy of Sciences \\
  $^{2}$Alibaba Group \quad $^{3}$University of Trento \quad $^{4}$Augusta University
}
\hypersetup{
  pdftitle={SkillCIR: Intent-Guided Skill Composition for Training-Free Composed Image Retrieval},
  pdfauthor={Yuanmin Tang, Lin Li, Yang Du, Yuan Gao, Massimiliano Mancini, Jun Song, Gaopeng Gou, Gang Xiong, Meikang Qiu, Cheng Yu, Bo Zheng}
}
\begin{document}
\maketitle
\begin{abstract}

Composed Image Retrieval (CIR) aims to retrieve a target image given a reference image and a textual modification. Existing training-free methods prompt a frozen multimodal large language model (MLLM) to infer the edit intent and rewrite the composed query into a target caption or an edited image. However, collapsing heterogeneous edit constraints into a global retrieval representation leaves limited means to execute each constraint during ranking. We argue that the bottleneck of training-free CIR lies not only in intent understanding, but also in intent execution. To address this \emph{intent execution gap}, we propose \textbf{\methodName{}}, a training-free framework that routes each inferred constraint to a specialized retrieval skill. Specifically, the frozen MLLM predicts a structured constraint plan that activates a query-specific subset of typed skills; each skill scores gallery candidates along one evidence channel, and the resulting scores are combined with explicit signs and checked by local verification. Across three benchmarks and three CLIP backbones, \methodName{} improves the primary metrics by 2.8 to 7.9 points over the prior training-free state of the art, without any parameter updates. Code is available at \url{https://github.com/Pter61/skillcir}.

\end{abstract}

\section{Introduction}
\label{sec:intro}

Given a reference image and a textual edit from a user, composed image retrieval (CIR) returns the corresponding target image from a gallery. CIR is attractive in any scenario requiring interactive visual search: the reference image anchors what should be preserved, while the text specifies what should change. CIR queries are also diverse, ranging from local attribute edits in fashion to entity removal and scene rewrites in open-domain photography~\cite{fashioniq,cirr,searle}. Training a dedicated CIR model for every domain is costly and often brittle, due to the need for large-scale triplet annotations (\textit{i.e.,} reference image, edit text, target image).

\begin{figure}[t]
  \centering
  \includegraphics[width=\linewidth]{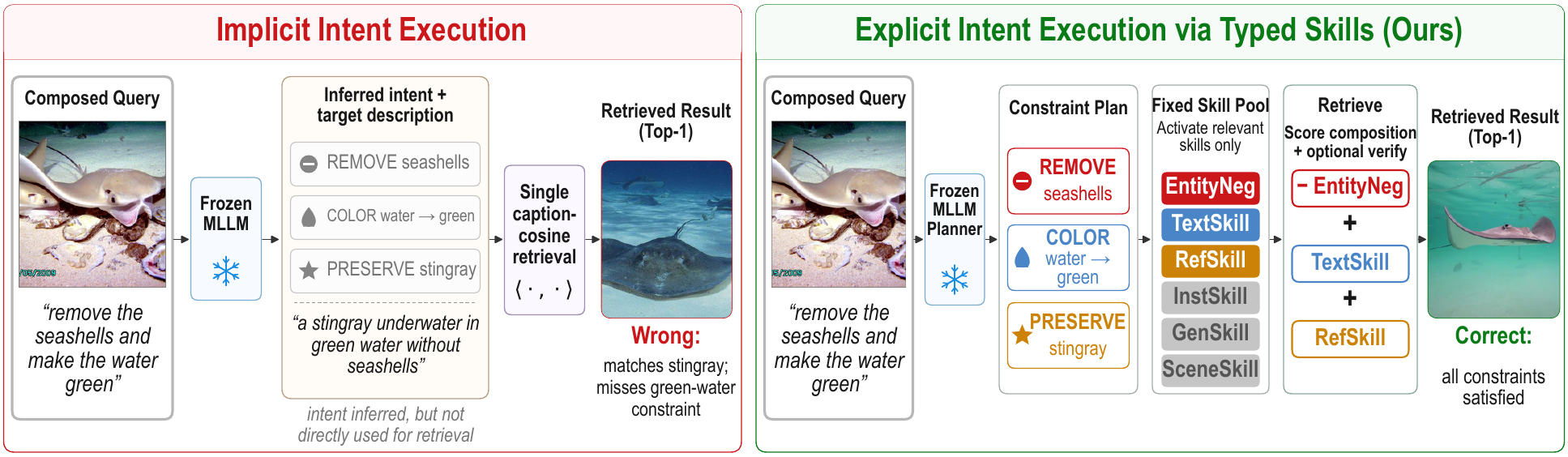}
  \caption{Illustration of our motivation. \textbf{(a)} Implicit intent execution in caption-based training-free CIR: the MLLM infers \emph{remove}+\emph{color}+\emph{preserve}, but the constraints collapse into a single caption similarity and a blue-water stingray is returned. \textbf{(b)} Our \methodName{} with explicit intent execution via typed skills: each constraint activates a typed skill (\texttt{EntityNeg}, \texttt{TextSkill}, \texttt{RefSkill}) and their signed composition returns the green-water target.}
  \label{fig:motivation}
\end{figure}

Recent training-free CIR methods have made substantial progress by using MLLMs to reason about the modification. However, most pipelines use this reasoning mainly to produce a target caption~\cite{cirevl,osrcir} or edited image, and even approaches that incorporate object cues~\cite{cotmr}, include/exclude reranking~\cite{gmixer}, or dual-branch verification~\cite{wiser} do not route each inferred constraint type to a dedicated scoring channel. We argue that the remaining bottleneck lies less in intent \emph{understanding} than in intent \emph{execution}: we call this the \textbf{intent execution gap}, the discrepancy between the fine-grained constraints a frozen MLLM can infer and what the retrieval representation explicitly acts on at ranking time. Figure~\ref{fig:motivation}(a) illustrates this gap on a representative query: the user asks to ``remove the seashells and make the water green'' on a stingray scene, and the MLLM correctly infers a \emph{remove} + \emph{color} + \emph{preserve} intent together with the target description ``a stingray underwater in green water without seashells'', yet caption-cosine retrieval returns a stingray whose water is still blue. The intent is inferred but not directly used for retrieval: once the constraints are collapsed into one similarity, they no longer bias ranking individually. Similar challenges arise when an edit carries multiple heterogeneous constraints, \textit{e.g.,} \emph{``change the dog breed and add a pirate hat''} (CIRCO) or \emph{``maroon short-sleeved shirt with no graphics''} (FashionIQ).

To address this limitation, we propose \textbf{\methodName{}}, a training-free framework that tackles the intent execution gap by routing each inferred constraint to a specialized retrieval skill, as shown in Figure~\ref{fig:motivation}(b). A frozen MLLM analyzes the composed query and predicts a structured constraint plan; the plan activates a query-specific subset of a fixed skill pool induced once offline from pseudo-triplets. For the stingray example, the planner maps the three constraints to three skills: \texttt{EntityNeg} repels seashell evidence, \texttt{TextSkill} scores the green-water target description, and \texttt{RefSkill} preserves the stingray; their per-skill candidate scores are combined with explicit signs into a single ranking, returning the green-water target that caption-cosine missed. By keeping each constraint as a separately scoreable channel rather than collapsing them into one embedding, \methodName{} brings intent reasoning closer to intent execution. This design draws on late-interaction retrieval~\cite{khattab2020colbert}: keeping per-channel evidence separate rather than averaging it into a single vector improves both multi-constraint matching and per-skill interpretability.

\noindent\textbf{Contributions.} To summarize: (1) We identify the \emph{intent execution gap} in training-free CIR: standard rewrite-and-retrieve pipelines collapse heterogeneous edit constraints into global similarity matching rather than executing each constraint on its own evidence channel. (2) We propose \methodName{}, a training-free framework that tackles this gap by routing each inferred constraint to a typed retrieval skill, linearly combining per-skill candidate scores with explicit attract/repel signs, and re-checking high-ranked candidates with local verification operators. (3) Across three benchmarks and three CLIP backbones, \methodName{} improves the primary metrics by 2.8 to 7.9 points over the prior training-free state of the art without any parameter updates, reaching $52.51\%$ average R@10 on FashionIQ, $41.80\%$ mAP@5 on CIRCO, and $88.64\%$ R@10 on CIRR.

\section{Related Work}
\label{sec:related}

\noindent\textbf{Composed Image Retrieval.}
Composed image retrieval (CIR) retrieves a target image from a query composed of a reference image and a text modification~\cite{vo2019composing}. Supervised CIR methods~\cite{cirr,artemis,sprc} learn task-specific composition models from annotated triplets, while CompoDiff~\cite{compodiff} trains a diffusion prior on synthetic triplets. Zero-shot CIR avoids target-domain annotations by mapping the reference image into pseudo-word tokens for CLIP retrieval~\cite{pic2word,searle,context_i2w,lincir,predicir}, training an MLLM query embedder with dual-level reranking (UniCVR~\cite{unicvr}), or using MLLM CoT to guide trained multi-level vision selection (MCoT-MVS~\cite{mcotmvs}). Recent training-free methods use MLLMs to infer the modification: CIReVL~\cite{cirevl} establishes the caption-modify-retrieve pattern, OSrCIR~\cite{osrcir} uses one-stage reflective CoT, LDRE~\cite{ldre} ensembles divergent captions, CoTMR~\cite{cotmr} combines target-caption similarity with positive and negative object scores, AutoCIR~\cite{autocir} uses an automatic multi-agent loop, Paracosm~\cite{paracosm} generates a synthetic ``mental image,'' and concurrent G-MIXER~\cite{gmixer} expands candidates with geodesic mixup and include/exclude re-ranking. WISER~\cite{wiser} is the closest training-free predecessor, generating both an edited caption and an edited image and adaptively fusing the T2I/I2I retrieval branches with candidate verification and refinement. While these works enrich target representations and incorporate fixed-pattern score fusion or verification, \methodName{} organizes retrieval around a query-specific plan over a fixed pool of typed skills, selectively activating and composing attractive, repulsive, local, and reference-relative evidence in candidate-score space.

\noindent\textbf{Decomposed Retrieval and Pseudo-Triplets.}
Beyond single-vector matching, several retrieval paradigms decompose evidence into finer units. ColBERT-style late interaction~\cite{khattab2020colbert,santhanam2022colbertv2} represents queries and documents with multiple token vectors and scores them via max-sim operations, while mixture-of-experts models~\cite{fedus2022switch} route inputs to specialized learned experts. Both designs improve matching through decomposed evidence, but require trained retrievers or learned routers. VISA~\cite{visa2025} uses visual abstraction and question answering to adapt gallery-side descriptions to the granularity of a text query, whereas our setting decomposes a reference-image edit into query-side candidate-scoring requirements. On the data side, MegaPairs~\cite{megapairs2025} synthesizes millions of pseudo-triplets to train BGE-VL retrievers, and PTG-FSCIR~\cite{ptg_fscir2024} uses pseudo-triplets for CIR pretraining. \methodName{} uses pseudo-triplets differently: rather than training a retriever or router, it uses an external MegaPairs subset once offline to induce and audit a fixed pool of retrieval skills, and a frozen MLLM selects which skills fire per query at test time. Prior CIR work has also examined preservation and modification, entity--action relations, and edit categories such as addition, replacement, and negation~\cite{ssn2024,encoder2025,context_i2w,macir2025}, which inform our six-intent taxonomy. Because the resulting skills carry explicit signs, score composition can directly repel candidates that violate removal or forbidden-entity constraints.

\noindent\textbf{LLM Agents, Tool Use, and Skills.}
Tool-augmented LLMs generate calls or plans to invoke actions, APIs, or expert models~\cite{yao2022react,schick2023toolformer,shen2023hugginggpt,hu2023avis}, and recent works further coordinate large-scale pretrained models or external knowledge in training-free and multimodal reasoning pipelines~\cite{feng2026training,min2026bootstrapping}. Recent multimodal agents extend this to interactive visual settings: SeeAct~\cite{zheng2024seeact} grounds GPT-4V plans into web actions, Vision Search Assistant~\cite{zhang2024vsa} combines VLMs with web agents for open-world visual search, and MMAT-1M~\cite{gao2025mmat} studies multimodal agent tuning with CoT, reflection, and dynamic tool use. Skill-library agents such as Voyager~\cite{wang2023voyager} also show that reusable skills can make LLM behavior more compositional. These systems inspire our use of planning and skills, but their tools execute external actions or solve intermediate tasks. \methodName{} is more constrained: a single frozen MLLM call selects retrieval skills, and each skill outputs candidate scores over the same gallery rather than executing web actions or generating an external answer trace, with the skill pool fixed offline rather than expanded per query; we discuss a tool-backed \texttt{SearchSkill} extension in Appendix~\ref{app:limitations}.

\section{Methodology}
\label{sec:method}

In this section we first formalize the training-free composed image retrieval problem and define a candidate score (\S\ref{sec:prelim}). We then present \methodName{} as three operations: a fixed \textbf{Skill Pool} of typed retrieval evidence induced offline from external pseudo-triplets (\S\ref{sec:skillpool}); a \textbf{Planner} that uses a frozen MLLM to identify which skills the edit requires and emit a target description (\S\ref{sec:planner}); and \textbf{Score Composition and Verification} that combines the per-skill evidence into a final ranking (\S\ref{sec:composition}--\S\ref{sec:verification}).

%% ──────────────────────────────────────────────
\subsection{Preliminary}
\label{sec:prelim}

Standard caption-based training-free CIR pipelines compress the composed query into a single target description and rank gallery candidates by one similarity score, leaving an \emph{intent execution gap} between what the MLLM reasons about and what the retriever can act on. \methodName{} tackles this gap by keeping each inferred edit constraint as a separately scoreable channel, executing the inferred intent at the moment of ranking instead of consuming it at the captioning step.

\begin{figure*}[t]
    \centering
    \includegraphics[width=\textwidth]{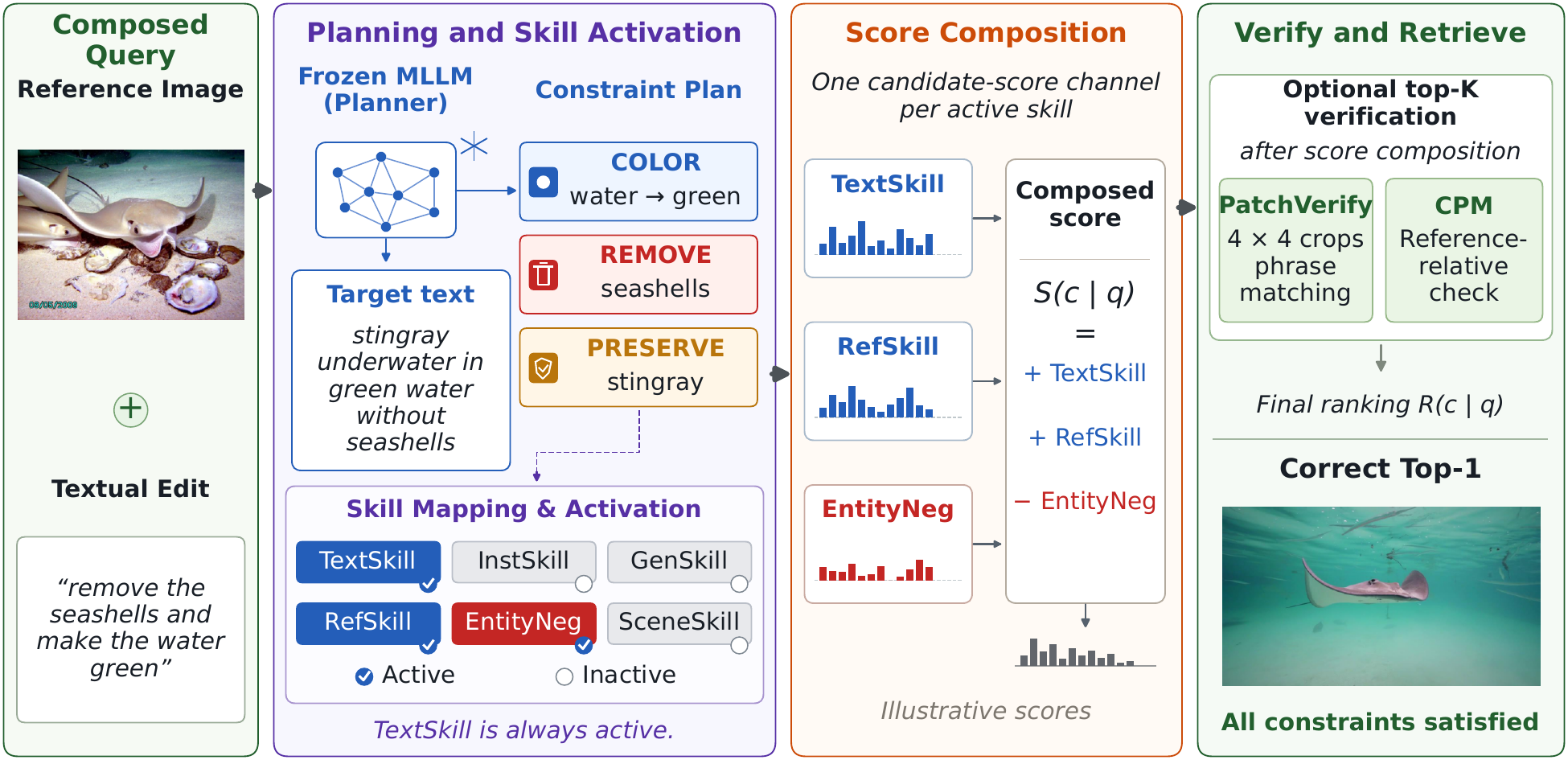}
    \caption{\textbf{\methodName{} overview.} \textbf{(1)} A frozen MLLM produces a target description and constraint plan. \textbf{(2)} The plan activates a subset of six skills induced offline from pseudo-triplets; for the stingray example, \texttt{TextSkill}, \texttt{RefSkill}, and \texttt{EntityNeg} are active. \textbf{(3)} Active CLIP cosine channels are combined with fixed signs (Eq.~\ref{eq:composition}); \texttt{SceneSkill} also uses component signs. \textbf{(4)} Top-$K$ candidates are re-checked by \texttt{PatchVerify} and \texttt{CPM}.}
    \label{fig:pipeline}
\end{figure*}

Given a reference image $I_r$ and a textual edit $T_m$, training-free CIR retrieves a target image $I_t$ from a gallery $\mathcal{D}$ using a frozen CLIP~\cite{clip} retriever (image encoder $\Psi_I$, text encoder $\Psi_T$ mapping into a shared $d$-dimensional space) and a frozen multimodal language model $\Psi_M$ that maps multimodal inputs to text, all without parameter updates~\cite{cirevl,osrcir}. A caption-based baseline turns the composed query into a single target description $T_t = \Psi_M(I_r, T_m)$ and ranks candidates by cosine similarity:
\begin{equation}
\label{eq:retrieval_base}
I_t \;=\; \underset{I \in \mathcal{D}}{\arg\max}\;
\frac{\Psi_I(I)^\top \Psi_T(T_t)}{\|\Psi_I(I)\| \cdot \|\Psi_T(T_t)\|}.
\end{equation}
\methodName{} replaces single-cosine composition with score-space composition. For skill $k$ and query $q$, $s_k(c \mid q) \in \mathbb{R}$ scores every candidate $c \in \mathcal{D}$ along one evidence channel; stacking over $c$ gives one score vector per skill, and composition combines these score vectors. Figure~\ref{fig:pipeline} gives the overview, with operations detailed in \S\ref{sec:skillpool}--\S\ref{sec:verification}.

%% ──────────────────────────────────────────────
\subsection{Skill Construction from Pseudo-Triplets}
\label{sec:skillpool}

To construct intent-relevant skills while keeping the zero-shot setting, we induce the skill pool offline from external pseudo-triplets and freeze it before any benchmark is touched. We randomly sample a set $\mathcal{P}_s$ of 50K reference--target--edit pseudo-triplets from MegaPairs~\citep{megapairs2025}, an open-domain corpus external to FashionIQ, CIRR, and CIRCO and not constructed from their retrieval labels. GPT-4o~\citep{openai2024gpt4o} identifies recurring edit types on $\mathcal{P}_s$, which the authors consolidate into six overlapping intent categories $\mathcal{T} = \{\text{attribute, add, remove, preserve, relation, scene}\}$ based on recurrence in the sampled edits and the need for distinct retrieval evidence; scene/global edits concern the background, viewpoint, layout, or spatial context of the overall image. With this schema fixed, GPT-4o assigns one or more intent labels to each pseudo-triplet, defining the intent-specific subsets $\mathcal{P}_s^{(t)} \subseteq \mathcal{P}_s$ for $t \in \mathcal{T}$.

We build a candidate skill pool $\mathcal{K}_0$ aligned with these edit needs and audit each candidate skill $k \in \mathcal{K}_0$ on $\mathcal{P}_s^{(t)}$ by removing it from the pool and computing the per-intent drop in $\mathrm{R@10}$:
\[
\Delta R_k^{(t)} \;=\; \mathrm{R@10}\!\big(\mathcal{K}_0;\, \mathcal{P}_s^{(t)}\big) \;-\; \mathrm{R@10}\!\big(\mathcal{K}_0 \setminus \{k\};\, \mathcal{P}_s^{(t)}\big).
\]
A candidate $k$ is retained only if removing it lowers $\mathrm{R@10}$ on at least one intent slice $t \in \mathcal{T}$, with the largest per-intent drops reported in Appendix~\ref{app:megapairs_audit_table}. The check is run intent by intent so contributions to specific edit types remain visible alongside the overall score. This MLLM-assisted, author-curated procedure yields a fixed pool $\mathcal{K}$ of \textbf{6 skills} with no retriever or planner parameter updates: \texttt{TextSkill}, \texttt{InstSkill}, \texttt{GenSkill}, \texttt{RefSkill}, \texttt{EntityNeg}, and \texttt{SceneSkill}. \texttt{TextSkill} scores candidates by CLIP text--image similarity against the target description and is activated for every query, while the other 5 skills add intent-specific evidence conditionally. The same pool $\mathcal{K}$ serves all three benchmarks without modification; per-benchmark variation comes from the planner's per-query subset selection, with overlapping roles supporting mixed queries.

\noindent\textbf{Hypothesis skills ($\sigma_k\!=\!+1$).} Hypothesis skills attract candidates toward the inferred target via a CLIP cosine similarity to a per-skill query embedding $\mathbf{q}_k(q)$, $s_k(c \mid q) = \cos(\mathbf{q}_k(q), \Psi_I(c))$ for $k \in \{\texttt{TextSkill}, \texttt{InstSkill}, \texttt{GenSkill}, \texttt{RefSkill}\}$. Specifically, $\mathbf{q}_k(q)$ is the encoded planner-produced target description $\Psi_T(T_t)$ (\texttt{TextSkill}; always activated), the encoded raw modification text $\Psi_T(T_m)$ (\texttt{InstSkill}), the encoded GPT-image-1 visual hypothesis $\Psi_I(\hat{I})$ (\texttt{GenSkill}), or the encoded reference image $\Psi_I(I_r)$ combined with a preservation gloss (\texttt{RefSkill}). Together they execute the \emph{target-description}, \emph{instruction-anchor}, \emph{visual-hypothesis}, and \emph{preservation} constraints. Per-skill implementation is in Appendix~\ref{app:skill_pool_full}.

\noindent\textbf{Removal and scene evidence.} \texttt{EntityNeg} computes the cosine $s_{\texttt{EntityNeg}}(c \mid q) = \cos(\Psi_T(T_{\text{remove}}),\allowbreak\Psi_I(c))$ between the removal phrase $T_{\text{remove}}$ and the candidate, which enters composition (\S\ref{sec:composition}) with a negative outer sign ($\sigma_{\texttt{EntityNeg}} = -1$) to repel candidates containing the removed entity. \texttt{SceneSkill} combines scene-level component phrases $\{\phi_j\}$ as $s_{\mathrm{scene}}(c\mid q)=\sum_j \epsilon_j s_j(c\mid q)$, where $s_j(c \mid q) = \cos(\Psi_T(\phi_j), \Psi_I(c))$ is the CLIP text--image cosine for phrase $\phi_j$. Must-avoid and negative-relation components have $\epsilon_j=-1$, while required-relation and viewpoint components have $\epsilon_j=+1$. Together they execute the \emph{removal} and \emph{scene/relation} constraints, with signs fixed by component type across queries.

%% ──────────────────────────────────────────────
\subsection{Planning and Skill Activation}
\label{sec:planner}

The planner translates the user's edit into a structured plan that the skills can act on. Given a query $q = (I_r, T_m)$ and the skill pool $\mathcal{K}$ from \S\ref{sec:skillpool}, a frozen MLLM $\Psi_M$ is prompted with chain-of-thought reasoning over the pool description and produces a plan with the following core fields in a single cached call:
\begin{equation}
\label{eq:plan}
\text{plan}(q) \;=\; \big(\mathcal{I}(q),\, \mathcal{A}(q),\, T_t\big) \;=\; \Psi_M(I_r, T_m \mid \mathcal{K}),
\end{equation}
where $\mathcal{I}(q) \subseteq \mathcal{T}$ is the set of active edit intents, $\mathcal{A}(q) \subseteq \mathcal{K}$ is the activated skill subset, and $T_t$ is the target description. The planner first identifies the active intents, then selects the skills whose evidence channels address each intent. \texttt{TextSkill} is in $\mathcal{A}(q)$ for every query because $T_t$ is always produced; the other 5 skills are added conditionally. The skill menu associates attribute and add with \texttt{InstSkill} / \texttt{GenSkill}, remove with \texttt{EntityNeg}, preserve with \texttt{RefSkill}, and relation or scene with \texttt{SceneSkill}; the MLLM can select multiple skills for mixed queries. For ``remove the seashells and make the water green'' on a stingray scene, the planner returns $\mathcal{I}(q) = \{\textsf{remove}, \textsf{attribute}, \textsf{preserve}\}$, $\mathcal{A}(q) = \{\texttt{TextSkill}, \texttt{EntityNeg}, \texttt{RefSkill}\}$, and $T_t =$ \emph{``stingray underwater in green water without seashells''}. Each activated skill $k \in \mathcal{A}(q)$ then scores every gallery candidate (\S\ref{sec:composition}); the intent set $\mathcal{I}(q)$ gates which verification operators run on the top-ranked candidates. The full prompt template, output schema, and an example completion are in Appendix~\ref{app:planner_prompt}.

%% ──────────────────────────────────────────────
\subsection{Score Composition}
\label{sec:composition}\label{sec:calibration}

Per-skill scores must combine without losing per-constraint identity. Before gallery scoring, FashionIQ applies database-side augmentation to gallery embeddings, while CIRR and CIRCO use the original embeddings. Each channel carries a fixed outer sign, with $\sigma_{\texttt{EntityNeg}}=-1$ and $\sigma_k=+1$ for the remaining skills since \texttt{SceneSkill} already incorporates its component signs $\epsilon_j$, and the composed score is the signed sum:
\begin{equation}
\label{eq:composition}
S(c \mid q) \;=\; \sum_{k \in \mathcal{A}(q)} \sigma_k \cdot s_k(c \mid q),
\end{equation}
with $\mathcal{A}(q)$ the planner-activated subset. No model parameters are updated; only fixed signs are used. Operating over candidate scores keeps each constraint as an inspectable channel and pairs directly with nonlinear crop verification, while remaining algebraically equivalent to combining the corresponding signed query embeddings for normalized linear cosine channels.

%% ──────────────────────────────────────────────
\subsection{Verification and Retrieval}
\label{sec:verification}

A high $S(c \mid q)$ can still rank a candidate near the top while missing a small local change or violating a reference-relative constraint. Two verification operators re-check the top-$K$ candidates after composition, with full equations given in Appendix~\ref{app:verification_equations}.

\noindent\textbf{PatchVerify.} \texttt{PatchVerify} divides each candidate into a $4 \times 4$ crop grid $\{c^{(p)}\}_{p=1}^{16}$ and matches planner-extracted must-contain phrases $\Phi^+(q)$ and must-avoid phrases $\Phi^-(q)$ to the most similar crop, rewarding required local details and penalizing forbidden content to execute the \emph{local-detail} constraint.

\noindent\textbf{Counterfactual Presence Matching (CPM).} \texttt{CPM} extends \texttt{PatchVerify} with reference-relative checks over \emph{add} phrases $\Phi^{\text{add}}(q)$ and \emph{remove} phrases $\Phi^{\text{remove}}(q)$ using patch activation $a_\phi(I) = \max_p \cos(\Psi_T(\phi), \Psi_I(I^{(p)}))$. Because the reference terms $a_\phi(I_r)$ are constant across candidates, they do not change the ordering among the verified top-$K$ candidates, while the candidate-dependent terms reward added content and penalize removed content to verify edit direction.

\noindent\textbf{Final ranking.} The final score adds verification to composition on the top-$K$ candidates:
\begin{equation}
\label{eq:retrieval}
\mathcal{R}(c \mid q) \;=\; S(c \mid q) \;+\; \Pi(c \mid q) \;+\; \Gamma(c \mid q),
\end{equation}
where $\Pi$ and $\Gamma$ are the \texttt{PatchVerify} and \texttt{CPM} terms, weighted by fixed dataset-specific coefficients and contributing $0$ when the planner does not activate them. Candidates are ranked by $\mathcal{R}(c \mid q)$, followed on CIRR by a fixed \texttt{InstSkill} tiebreaker for near ties; DBA, coefficient values, and tiebreaker details are given in Appendix~\ref{app:impl}.

\section{Experiments}
\label{sec:exp}

\begin{table}[t]
\centering
\caption{\textbf{FashionIQ validation results.} In each backbone block, training-based methods precede the inner rule and training-free methods (grey) follow it. \textbf{Bold}/\underline{underline} marks the best/second-best training-free result per backbone. ViT-G/14 denotes OpenCLIP ViT-bigG/14.}
\label{tab:main_fiq}
\setlength{\tabcolsep}{3pt}
\renewcommand{\arraystretch}{0.92}
\resizebox{\textwidth}{!}{%
\begin{tabular}{l|l|cc|cc|cc|cc}
\toprule
& & \multicolumn{2}{c|}{\textbf{Shirt}} & \multicolumn{2}{c|}{\textbf{Dress}} & \multicolumn{2}{c|}{\textbf{TopTee}} & \multicolumn{2}{c}{\textbf{Avg}} \\
\cmidrule(lr){3-4}\cmidrule(lr){5-6}\cmidrule(lr){7-8}\cmidrule(lr){9-10}
Backbone & Method & R@10 & R@50 & R@10 & R@50 & R@10 & R@50 & R@10 & R@50 \\
\midrule
\multirow{6}{*}{ViT-B/32}
  & SEARLE~\citep{searle}                 & 24.44 & 41.61 & 18.54 & 39.51 & 25.70 & 46.46 & 22.89 & 42.53 \\
\cmidrule(lr){2-10}
  & \greycell CIReVL~\citep{cirevl}       & \greycell 28.36 & \greycell 47.84 & \greycell 25.29 & \greycell 46.36 & \greycell 31.21 & \greycell 53.85 & \greycell 28.29 & \greycell 49.35 \\
  & \greycell OSrCIR~\citep{osrcir}       & \greycell 31.16 & \greycell 51.13 & \greycell 29.35 & \greycell 50.37 & \greycell 36.51 & \greycell 58.71 & \greycell 32.34 & \greycell 53.40 \\
  & \greycell G-MIXER~\citep{gmixer}      & \greycell 37.24 & \greycell 55.99 & \greycell 36.39 & \greycell \underline{58.21} & \greycell 45.23 & \greycell \underline{64.10} & \greycell 39.62 & \greycell \underline{59.43} \\
  & \greycell WISER~\citep{wiser}         & \greycell \underline{41.51} & \greycell \underline{56.92} & \greycell \underline{37.48} & \greycell 56.97 & \greycell \underline{46.97} & \greycell 62.32 & \greycell \underline{41.99} & \greycell 58.74 \\
  & \greycell \textbf{\methodName{}} & \greycell \textbf{47.62} & \greycell \textbf{63.18} & \greycell \textbf{42.71} & \greycell \textbf{62.53} & \greycell \textbf{50.14} & \greycell \textbf{67.41} & \greycell \textbf{46.82} & \greycell \textbf{64.37} \\
\midrule
\multirow{7}{*}{ViT-L/14}
  & LinCIR~\citep{lincir}                 & 29.10 & 46.81 & 20.92 & 42.44 & 28.81 & 50.18 & 26.28 & 46.49 \\
  & PrediCIR~\citep{predicir}             & 31.80 & 52.00 & 25.40 & 49.50 & 33.10 & 55.40 & 30.10 & 52.30 \\
\cmidrule(lr){2-10}
  & \greycell CIReVL~\citep{cirevl}       & \greycell 29.49 & \greycell 47.40 & \greycell 24.79 & \greycell 44.76 & \greycell 31.36 & \greycell 53.65 & \greycell 28.55 & \greycell 48.57 \\
  & \greycell OSrCIR~\citep{osrcir}       & \greycell 33.17 & \greycell 52.03 & \greycell 29.70 & \greycell 51.81 & \greycell 36.92 & \greycell 59.27 & \greycell 33.26 & \greycell 54.37 \\
  & \greycell G-MIXER~\citep{gmixer}      & \greycell 40.87 & \greycell \underline{60.35} & \greycell 37.98 & \greycell \underline{60.93} & \greycell \underline{46.91} & \greycell \underline{66.14} & \greycell 41.92 & \greycell \underline{62.47} \\
  & \greycell WISER~\citep{wiser}         & \greycell \underline{43.13} & \greycell 57.85 & \greycell \underline{38.42} & \greycell 55.92 & \greycell 45.39 & \greycell 61.50 & \greycell \underline{42.17} & \greycell 58.51 \\
  & \greycell \textbf{\methodName{}} & \greycell \textbf{49.83} & \greycell \textbf{65.91} & \greycell \textbf{44.27} & \greycell \textbf{64.83} & \greycell \textbf{52.16} & \greycell \textbf{69.27} & \greycell \textbf{48.75} & \greycell \textbf{66.67} \\
\midrule
\multirow{7}{*}{ViT-G/14}
  & LinCIR~\citep{lincir}                 & 46.76 & 65.11 & 38.08 & 60.88 & 50.48 & 71.09 & 45.11 & 65.69 \\
  & PrediCIR~\citep{predicir}             & 48.20 & 67.40 & 39.70 & 62.40 & 53.70 & 73.60 & 47.20 & 67.80 \\
\cmidrule(lr){2-10}
  & \greycell CIReVL~\citep{cirevl}       & \greycell 33.71 & \greycell 51.42 & \greycell 27.07 & \greycell 49.53 & \greycell 35.80 & \greycell 56.14 & \greycell 32.19 & \greycell 52.36 \\
  & \greycell OSrCIR~\citep{osrcir}       & \greycell 38.65 & \greycell 54.71 & \greycell 33.02 & \greycell 54.78 & \greycell 41.04 & \greycell 61.83 & \greycell 37.57 & \greycell 57.11 \\
  & \greycell G-MIXER~\citep{gmixer}      & \greycell 39.65 & \greycell 59.61 & \greycell 34.71 & \greycell \underline{58.85} & \greycell 44.77 & \greycell \underline{67.47} & \greycell 39.71 & \greycell 61.98 \\
  & \greycell WISER~\citep{wiser}         & \greycell \underline{45.98} & \greycell \underline{61.58} & \greycell \underline{38.57} & \greycell 58.35 & \greycell \underline{49.21} & \greycell 66.96 & \greycell \underline{44.59} & \greycell \underline{62.30} \\
  & \greycell \textbf{\methodName{}} & \greycell \textbf{53.39} & \greycell \textbf{70.43} & \greycell \textbf{47.94} & \greycell \textbf{69.58} & \greycell \textbf{56.20} & \greycell \textbf{73.12} & \greycell \textbf{52.51} & \greycell \textbf{71.04} \\
\bottomrule
\end{tabular}}
\end{table}

\noindent\textbf{Datasets and metrics.} We evaluate on three standard CIR benchmarks: FashionIQ~\citep{fashioniq} for fine-grained fashion attribute edits, CIRR~\citep{cirr} for general-domain composed queries built on NLVR$^2$, and CIRCO~\citep{searle} for open-domain composed queries with multiple ground-truths to mitigate false negatives. Following each benchmark's official protocol on FashionIQ validation and CIRR and CIRCO test, we report category-averaged Recall@$k$ (R@$k$) for FashionIQ, full-gallery R@$k$ and Recall$_{\text{Subset}}$@$k$ for CIRR, and mean average precision (mAP@$k$) for CIRCO. Dataset statistics, splits, and evaluation servers are in Appendix~\ref{app:datasets}.

\noindent\textbf{Baselines.} We compare against training-based methods (SEARLE~\citep{searle}, LinCIR~\citep{lincir}, PrediCIR~\citep{predicir}) and training-free methods: \textbf{CIReVL}~\citep{cirevl}, captioner $+$ LLM rewriting; \textbf{OSrCIR}~\citep{osrcir}, one-stage reflective CoT; \textbf{LDRE}~\citep{ldre}, divergent caption ensembles, and \textbf{LDRE+IP-CIR}~\citep{ipcir2025}, which augments them with generated image proxies; \textbf{G-MIXER}~\citep{gmixer}, geodesic mixup with explicit re-ranking; and \textbf{WISER}~\citep{wiser}, multi-channel composed retrieval with MLLM verification and refinement. Main-table baseline values are taken from their publications; the refined-query and reranking comparisons use the matched settings described below.

\noindent\textbf{Implementation details.} We use GPT-4o~\citep{openai2024gpt4o} as the default MLLM planner with temperature 0, and report ablations with Claude Opus~4.6~\citep{claude2025}, GPT-4.1~\citep{openai2025gpt41}, and the open-source Qwen3-VL~\citep{qwen3vl2025}. All retrieval runs on a single NVIDIA H100 GPU with CLIP weights from OpenCLIP~\citep{openclip} (ViT-B/32, ViT-L/14, and the default ViT-bigG/14, LAION-2B). For \texttt{GenSkill}, we use GPT-image-1 to synthesize visual hypotheses, with FLUX.1 Kontext (\texttt{[dev]})~\citep{flux_dev} and SDXL-Turbo~\citep{sdxl_turbo} reported as open-weight generator ablations. A randomly sampled 50K MegaPairs~\citep{megapairs2025} subset is used once offline for skill-pool induction (\S\ref{sec:skillpool}); no gradient training is involved. Per-skill signs are fixed across benchmarks; CIRR verification uses top-$K=10$, and skill scores and verification operators are cached across runs. Full prompts and post-processing details are in Appendix~\ref{app:impl} and Appendix~\ref{app:planner_prompt}.

\subsection{Main Results}
\label{sec:main_results}

\begin{table}[t]
\centering
\caption{\textbf{CIRCO and CIRR test results.} In each backbone block, training-based methods precede the inner rule and training-free methods (grey) follow it. \textbf{Bold}/\underline{underline} marks the best/second-best training-free result per backbone.}
\label{tab:main_cirr_circo}
\setlength{\tabcolsep}{3pt}
\renewcommand{\arraystretch}{0.92}
\resizebox{\textwidth}{!}{%
\begin{tabular}{l|l|cccc|ccc|ccc}
\toprule
& & \multicolumn{4}{c|}{\textbf{CIRCO (test)}} & \multicolumn{3}{c|}{\textbf{CIRR Recall@$k$}} & \multicolumn{3}{c}{\textbf{CIRR Recall$_{\text{Subset}}$@$k$}} \\
\cmidrule(lr){3-6}\cmidrule(lr){7-9}\cmidrule(lr){10-12}
Backbone & Method & mAP@5 & mAP@10 & mAP@25 & mAP@50 & $k{=}1$ & $k{=}5$ & $k{=}10$ & $k{=}1$ & $k{=}2$ & $k{=}3$ \\
\midrule
\multirow{6}{*}{ViT-B/32}
  & SEARLE~\citep{searle}                 & 9.35  & 9.94  & 11.13 & 11.84 & 24.00 & 53.42 & 66.82 & 54.89 & 76.60 & 88.19 \\
\cmidrule(lr){2-12}
  & \greycell CIReVL~\citep{cirevl}       & \greycell 14.94 & \greycell 15.42 & \greycell 17.00 & \greycell 17.82 & \greycell 23.94 & \greycell 52.51 & \greycell 66.00 & \greycell 60.17 & \greycell 80.05 & \greycell 90.19 \\
  & \greycell OSrCIR~\citep{osrcir}       & \greycell 18.04 & \greycell 19.17 & \greycell 20.94 & \greycell 21.85 & \greycell 25.42 & \greycell 54.54 & \greycell 68.19 & \greycell 62.31 & \greycell 80.86 & \greycell 91.13 \\
  & \greycell G-MIXER~\citep{gmixer}      & \greycell 21.33 & \greycell 22.00 & \greycell 24.00 & \greycell 24.98 & \greycell 35.18 & \greycell 66.19 & \greycell 76.82 & \greycell 69.98 & \greycell 85.78 & \greycell \underline{92.92} \\
  & \greycell WISER~\citep{wiser}         & \greycell \underline{32.23} & \greycell \underline{33.18} & \greycell \underline{34.82} & \greycell \underline{35.35} & \greycell \underline{49.45} & \greycell \underline{76.55} & \greycell \underline{85.21} & \greycell \underline{77.30} & \greycell \underline{88.63} & \greycell 92.27 \\
  & \greycell \methodName{} & \greycell \textbf{36.45} & \greycell \textbf{37.20} & \greycell \textbf{40.15} & \greycell \textbf{41.30} & \greycell \textbf{49.78} & \greycell \textbf{79.50} & \greycell \textbf{88.05} & \greycell \textbf{77.58} & \greycell \textbf{89.05} & \greycell \textbf{94.50} \\
\midrule
\multirow{7}{*}{ViT-L/14}
  & LinCIR~\citep{lincir}                 & 12.59 & 13.58 & 15.00 & 15.85 & 25.04 & 53.25 & 66.68 & 57.11 & 77.37 & 88.89 \\
  & PrediCIR~\citep{predicir}             & 15.70 & 17.10 & 18.60 & 19.30 & 27.20 & 57.00 & 70.20 & --- & --- & --- \\
\cmidrule(lr){2-12}
  & \greycell CIReVL~\citep{cirevl}       & \greycell 18.57 & \greycell 19.01 & \greycell 20.89 & \greycell 21.80 & \greycell 24.55 & \greycell 52.31 & \greycell 64.92 & \greycell 59.54 & \greycell 79.88 & \greycell 89.69 \\
  & \greycell OSrCIR~\citep{osrcir}       & \greycell 23.87 & \greycell 25.33 & \greycell 27.84 & \greycell 28.97 & \greycell 29.45 & \greycell 57.68 & \greycell 69.86 & \greycell 62.12 & \greycell 81.92 & \greycell 91.10 \\
  & \greycell G-MIXER~\citep{gmixer}      & \greycell 28.29 & \greycell 29.04 & \greycell 31.44 & \greycell 32.39 & \greycell 37.42 & \greycell 67.69 & \greycell 78.58 & \greycell 71.88 & \greycell 87.04 & \greycell \underline{92.82} \\
  & \greycell WISER~\citep{wiser}         & \greycell \underline{35.10} & \greycell \underline{36.30} & \greycell \underline{38.46} & \greycell \underline{39.15} & \greycell \underline{49.23} & \greycell \underline{76.72} & \greycell \underline{85.11} & \greycell \underline{77.81} & \greycell \underline{88.89} & \greycell 92.77 \\
  & \greycell \methodName{} & \greycell \textbf{40.10} & \greycell \textbf{40.95} & \greycell \textbf{44.75} & \greycell \textbf{46.20} & \greycell \textbf{49.61} & \greycell \textbf{80.05} & \greycell \textbf{88.55} & \greycell \textbf{78.05} & \greycell \textbf{89.20} & \greycell \textbf{94.85} \\
\midrule
\multirow{7}{*}{ViT-G/14}
  & LinCIR~\citep{lincir}                 & 19.71 & 21.01 & 23.13 & 24.18 & 35.25 & 64.72 & 76.05 & 63.35 & 82.22 & 91.98 \\
  & PrediCIR~\citep{predicir}             & 23.70 & 24.60 & 25.40 & 26.00 & 37.00 & 66.10 & 77.90 & --- & --- & --- \\
\cmidrule(lr){2-12}
  & \greycell CIReVL~\citep{cirevl}       & \greycell 26.77 & \greycell 27.59 & \greycell 29.96 & \greycell 31.03 & \greycell 34.65 & \greycell 64.29 & \greycell 75.06 & \greycell 67.95 & \greycell 84.87 & \greycell 93.21 \\
  & \greycell OSrCIR~\citep{osrcir}       & \greycell 30.47 & \greycell 31.14 & \greycell 35.03 & \greycell 36.59 & \greycell 37.26 & \greycell 67.25 & \greycell 77.33 & \greycell 69.22 & \greycell 85.28 & \greycell 93.55 \\
  & \greycell G-MIXER~\citep{gmixer}      & \greycell 31.79 & \greycell 32.54 & \greycell 35.49 & \greycell 36.87 & \greycell 39.18 & \greycell 69.83 & \greycell 79.35 & \greycell 72.36 & \greycell 87.25 & \greycell \underline{93.85} \\
  & \greycell WISER~\citep{wiser}         & \greycell \underline{36.53} & \greycell \underline{38.14} & \greycell \underline{40.46} & \greycell \underline{41.26} & \greycell \textbf{49.54} & \greycell \underline{77.40} & \greycell \underline{85.76} & \greycell \textbf{78.10} & \greycell \underline{89.06} & \greycell 92.68 \\
  & \greycell \methodName{} & \greycell \textbf{41.80} & \greycell \textbf{41.83} & \greycell \textbf{46.72} & \greycell \textbf{48.06} & \greycell \underline{49.06} & \greycell \textbf{80.17} & \greycell \textbf{88.64} & \greycell \underline{77.42} & \greycell \textbf{89.36} & \greycell \textbf{95.18} \\
  % & \greycell \methodName{}-precision$^\dagger$ & \greycell n/a & \greycell n/a & \greycell n/a & \greycell n/a & \greycell \textbf{57.76} & \greycell $=$ & \greycell $=$ & \greycell $=$ & \greycell $=$ & \greycell $=$ \\
\bottomrule
\end{tabular}}
\end{table}

Tables~\ref{tab:main_fiq} and~\ref{tab:main_cirr_circo} examine whether routing each inferred constraint to its own scoring channel addresses the intent execution gap in practice across three benchmarks that span the constraint-mix spectrum \methodName{} is designed to handle: attribute-heavy FashionIQ, mixed-intent CIRR, and scene-heavy CIRCO. With the default ViT-G/14 backbone, \methodName{} reaches 52.51\% average R@10 on FashionIQ, improving over WISER by 7.92 points and over CIReVL by 20.32 points. On CIRCO, \methodName{} reaches 41.80\% mAP@5 and 41.83\% mAP@10, improving over WISER by 5.27 and 3.69 points. On CIRR, \methodName{} reaches 88.64\% R@10 and 80.17\% R@5, improving over WISER by 2.88 and 2.77 points. It trails WISER slightly by 0.48 points on CIRR R@1 and 0.68 points on subset R@1, reflecting the top-1 sensitivity of the rerank-free dual-encoder setting. On the smaller B/32 and L/14 backbones the trends are consistent, with FashionIQ average R@10 improving over WISER by 4.83 and 6.58 points and CIRCO mAP@10 by 4.02 and 4.65 points. For the additional ViT-G/14 baselines, LDRE~\citep{ldre} achieves 36.15 CIRR R@1 and 31.12 CIRCO mAP@5, while LDRE+IP-CIR~\citep{ipcir2025} reaches 39.25 and 32.75, respectively; \methodName{} exceeds the latter by 9.81 and 9.05 points. In addition, \methodName{} outperforms OSrCIR and WISER on Refined-CIRR and Refined-FashionIQ~\citep{huynh2025collm}, improving over WISER by 5.9 R@1 points on Refined-CIRR and 5.5 average R@10 points on Refined-FashionIQ, as reported in Table~\ref{tab:refined} of Appendix~\ref{app:additional_protocols}.

\begin{figure}[t]
\centering
\includegraphics[width=\linewidth]{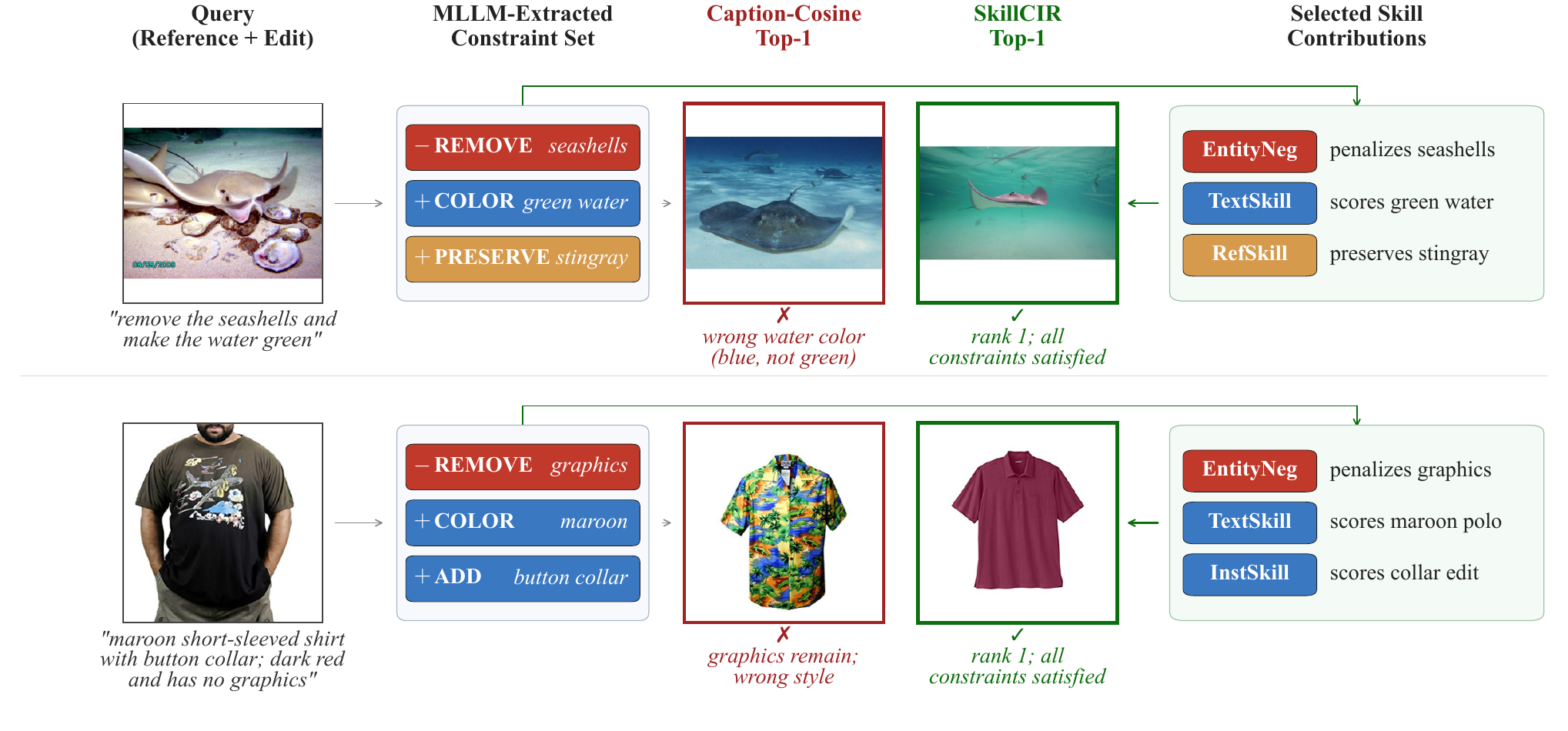}
\caption{\textbf{Qualitative comparison of caption-cosine and \methodName{} top-1 results.} Typed skills execute the green-water edit (row 1) and graphic-removal edit (row 2). \texttt{TextSkill} is always active; highlighted skills show their contributions. More examples are in Appendix~\ref{app:qualitative_extra}.}
\label{fig:qualitative}
\end{figure}

\noindent\textbf{Qualitative comparison.} Figure~\ref{fig:qualitative} illustrates where per-skill execution changes the top-1. In the first row, caption-cosine returns a result that matches the dominant subject but misses both the negation and the green-water edit; \methodName{}'s \texttt{EntityNeg} penalizes the removed-entity evidence while \texttt{TextSkill} and \texttt{RefSkill} score the target description and preserve the subject identity, recovering the correct target. In the second row, caption-cosine matches the dominant attributes but retains graphics despite the \emph{no-graphics} instruction; \methodName{}'s \texttt{EntityNeg} penalizes candidates that violate the negation while positive channels score the requested appearance and collar detail. Extended examples spanning attribute, removal, type-change, add, and replace edits are in Appendix~\ref{app:qualitative_extra}.

\noindent\textbf{Reranking comparison.} Table~\ref{tab:reranker} applies Qwen3-VL-Reranker-8B~\citep{qwen3vlretrieval2026} to \texttt{TextSkill}-only and \methodName{} with the same candidate-pool size, prompt, and inference settings. Reranking improves the two paths by 6.01 and 2.07 average R@10 points, respectively; with the reranker fixed, the \methodName{} path remains 3.81 points higher. The optional reranker adds a local 8B model with a measured peak GPU-memory footprint of 17.5\,GB and is excluded from the base latency.

\begin{table}[t]
\centering
\caption{FashionIQ average R@10 (val, ViT-bigG/14) with and without Qwen3-VL-Reranker-8B.}
\label{tab:reranker}
\small
\setlength{\tabcolsep}{6pt}
\begin{tabular}{lcr}
\toprule
Candidate generator & 8B reranker & Avg R@10 \\
\midrule
TextSkill-only & No & 44.76 \\
TextSkill-only & Yes & 50.77 \\
\greycell \methodName{} & \greycell No & \greycell 52.51 \\
\greycell \methodName{} & \greycell Yes & \greycell 54.58 \\
\bottomrule
\end{tabular}
\end{table}

\subsection{Ablation Study}
\label{sec:ablation}\label{sec:per_skill_ablation}\label{sec:planner_substitutions}

\begin{table}[t]
\centering
\caption{Ablation on CIRR (test) and FashionIQ (val), ViT-bigG/14, with GPT-4o as the default planner. Routing alternatives retain the MLLM-generated target description.}
\label{tab:per_skill_main}\label{tab:engine_generalization}\label{tab:app_gen_oss}
\small
\setlength{\tabcolsep}{4pt}
\renewcommand{\arraystretch}{0.92}
\setlength{\aboverulesep}{0.3ex}
\setlength{\belowrulesep}{0.4ex}
\begin{tabular}{lrrrrr}
\toprule
& \multicolumn{3}{c}{CIRR} & \multicolumn{2}{c}{FashionIQ} \\
\cmidrule(lr){2-4}\cmidrule(lr){5-6}
Configuration & R@1 & R@5 & R@10 & R@10 & R@50 \\
\midrule
\greycell Full \methodName{} & \greycell 49.06 & \greycell 80.17 & \greycell 88.64 & \greycell 52.51 & \greycell 71.04 \\
\midrule
\multicolumn{6}{l}{\textit{Module ablations}} \\
Without GenSkill & 47.43 & 78.21 & 87.18 & 51.27 & 69.91 \\
Without InstSkill & 47.69 & 78.49 & 87.31 & 51.13 & 69.62 \\
Without EntityNeg & 47.51 & 78.32 & 87.22 & 51.45 & 69.93 \\
Without SceneSkill & 47.18 & 78.05 & 86.93 & 52.08 & 70.61 \\
Without PatchVerify & 47.83 & 78.71 & 87.49 & 50.96 & 69.71 \\
Without CPM & 47.71 & 78.58 & 87.39 & 51.42 & 70.13 \\
All-positive composition & 46.43 & 77.18 & 86.31 & 50.06 & 69.43 \\
\midrule
\multicolumn{6}{l}{\textit{Routing alternatives}} \\
All skills active & 47.80 & 78.84 & 87.62 & 51.74 & 70.18 \\
Random 50\% skill mask & 46.20 & 76.95 & 86.13 & 49.83 & 69.21 \\
Keyword skill selection & 48.40 & 79.27 & 88.06 & 52.15 & 70.71 \\
\midrule
\multicolumn{6}{l}{\textit{GenSkill image generator}} \\
FLUX.1 Kontext~\citep{flux_dev} & 48.85 & 79.94 & 88.41 & 52.34 & 70.86 \\
SDXL-Turbo~\citep{sdxl_turbo} & 47.63 & 78.71 & 87.18 & 51.42 & 69.87 \\
\midrule
\multicolumn{6}{l}{\textit{Planner MLLM substitutions}} \\
Claude Opus 4.6~\citep{claude2025} & 49.23 & 80.36 & 88.79 & 52.68 & 71.21 \\
GPT-4.1~\citep{openai2025gpt41} & 49.17 & 80.28 & 88.72 & 52.62 & 71.13 \\
Qwen3-VL~\citep{qwen3vl2025} & 48.45 & 79.56 & 87.91 & 51.83 & 70.31 \\
\bottomrule
\end{tabular}
\end{table}

% Queue the intent audit early so it can share the next page-top float area.
\begin{figure}[t]
\centering
\includegraphics[width=\linewidth]{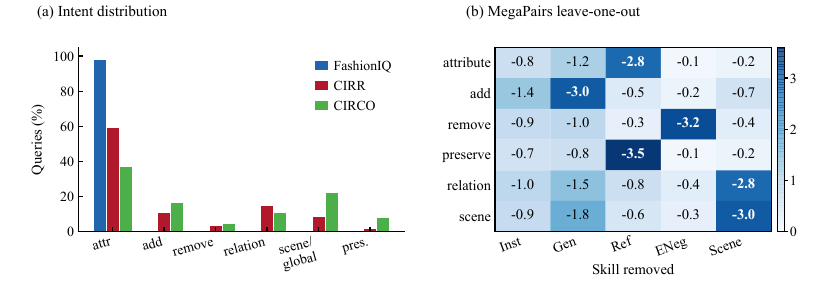}
\caption{\textbf{Intent distribution and skill specialization.} \textbf{(a)} Per-benchmark intent distribution; \emph{scene/global} covers background, viewpoint, layout, or spatial context. \textbf{(b)} MegaPairs per-intent $\Delta\mathrm{R@10}$ after removing each conditional skill. Bold marks the largest decrease per row; \texttt{TextSkill} remains active.}
\label{fig:intent_dist}\label{fig:skill_audit}
\end{figure}

If \methodName{} effectively narrows the intent execution gap, each component of its execution stack should contribute, and Table~\ref{tab:per_skill_main} ablates the stack in four groups. \textbf{(1) Module ablations.} Removing any ablated skill or verification operator reduces CIRR R@1 by $1.23$--$1.88$ points in line with each benchmark's intent mix in Figure~\ref{fig:intent_dist}: removing \texttt{SceneSkill} lowers CIRR R@1 most by $1.88$ points, whereas removing \texttt{PatchVerify} lowers FashionIQ R@10 most by $1.55$ points. Overall, the full system improves over the matched \texttt{TextSkill}-only control by $3.04$ CIRR R@1 points from $46.02$ to $49.06$, while \texttt{RefSkill} is evaluated in the MegaPairs leave-one-out audit in Figure~\ref{fig:skill_audit}(b). \textbf{(2) Signed composition.} Replacing the signed sum with a uniform positive sum drops CIRR R@1 by $2.63$ points and FashionIQ average R@10 by $2.45$ points, indicating that the negative sign on constraint skills repels violating candidates. \textbf{(3) Planner alternatives.} Activating all skills reduces CIRR R@1 by $1.26$ points, random $50\%$ masking reduces it by $2.86$ points, and a deterministic keyword parser retaining the MLLM target description trails by $0.66$ CIRR R@1 and $0.36$ FashionIQ average R@10, showing that routing contributes beyond skill availability. \textbf{\mbox{(4) Upstream engine substitutions.}}\vadjust{\nobreak} Replacing GPT-image-1 with FLUX.1 Kontext or SDXL-Turbo changes CIRR R@1 by $-0.21$ or $-1.43$ points, and substituting the planner across MLLMs keeps CIRR R@1 within $48.45$--$49.23$ and FashionIQ average R@10 within $51.83$--$52.68$, as detailed in Appendix~\ref{app:generalization}. Together, typed skills, signed composition, and query-specific MLLM routing all contribute to closing the gap.

\subsection{Planner and Verification Analysis}
\label{sec:analysis}

\begin{figure}[t]
\centering
\includegraphics[width=\linewidth]{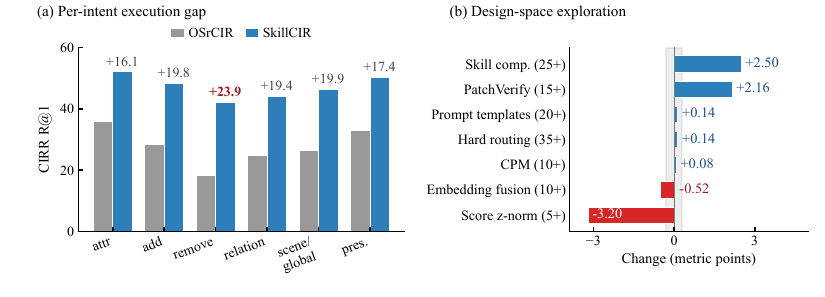}
\caption{\textbf{Per-intent performance and design analysis.} \textbf{(a)} CIRR R@1 and gains over OSrCIR, using the intent groups in Figure~\ref{fig:intent_dist}. \textbf{(b)} Post-hoc design comparisons after freezing the configuration on MegaPairs (run counts in parentheses): \texttt{PatchVerify} uses CIRCO mAP@5, \texttt{CPM} CIRR R@10, normalization FashionIQ average R@10, and the other four categories CIRR R@1.}
\label{fig:analysis}
\end{figure}

Figures~\ref{fig:intent_dist} and~\ref{fig:analysis} diagnose intent specialization, per-intent CIRR recall, and 170+ post-hoc design runs.

\noindent\textbf{Skill induction transfers.}
Figure~\ref{fig:skill_audit}(b) shows conditional-skill specialization on the external 50K MegaPairs pool, matching the CIRR removal pattern in Table~\ref{tab:per_skill_main}: for every intent except \emph{attribute}, where removing \texttt{RefSkill} hurts most at $-2.8$ R@10, the largest drop aligns with the dedicated channel for that constraint, namely $-3.2$ from \texttt{EntityNeg} on \emph{remove}, $-3.5$ from \texttt{RefSkill} on \emph{preserve}, and $-3.0$ from \texttt{SceneSkill} on \emph{scene/global}, with full results including \texttt{TextSkill} in Appendix~\ref{app:megapairs_audit_table}. The fixed pool transfers across FashionIQ, CIRR, and CIRCO via per-query subset selection.

\noindent\textbf{Per-intent comparison.}
Figure~\ref{fig:analysis}(a) compares per-intent R@1 against OSrCIR~\citep{osrcir} on CIRR val, where per-query labels are available: the gain widens from $+16.1$ on \emph{attribute} to $+23.9$ on \emph{remove} and $+19.4$ on \emph{relation}, where execution requires explicit suppression or relational evidence. Alongside the routing controls in \S\ref{sec:ablation}, this indicates that both dedicated channels and selective activation contribute.

\noindent\textbf{Design-space exploration.}
Figure~\ref{fig:analysis}(b) summarizes 170+ post-hoc design runs detailed in Appendix~\ref{app:design_space}: skill-pool composition adds $+2.50$ CIRR R@1 and \texttt{PatchVerify} adds $+2.16$ CIRCO mAP@5, dominating their respective comparisons, whereas prompt templates and hard routing saturate near $+0.14$. Per-benchmark variation is planner-driven: hypothesis skills on FashionIQ, \texttt{EntityNeg} and \texttt{PatchVerify} on CIRR removal and relation queries, and \texttt{SceneSkill} and \texttt{PatchVerify} on CIRCO. Bootstrap intervals and the GPT-image-2 study are in Appendix~\ref{app:results}.

\noindent\textbf{Planner diagnostics.}
Including always-active \texttt{TextSkill}, mean active-skill counts are 2.61 on FashionIQ and 3.07 on CIRR and CIRCO, as reported in Appendix~\ref{app:skill_activation_rates}. \texttt{EntityNeg} activates on only 4.8\% of non-removal queries (138/2,886), while raising CIRR val removal R@1 from 39.86 when inactive to 48.60 when active in Appendix~\ref{app:planner_diagnostic}; rule-based removal-phrase extraction reaches $\sim$85\% precision relative to the MLLM planner in Appendix~\ref{app:planner_prompt}. Across 15+ configurations, soft intent-dependent weighting improved pre-verification CIRR R@1 by up to 1.60 points without further post-verification gain.

\noindent\textbf{Runtime.}
Over a 100-query CIRR trace with cached gallery embeddings and visual hypotheses, \methodName{} averages 3.0\,s/query, comprising 1.8\,s for planning, 0.7\,s for conditional top-10 verification, and 0.05\,s for score composition. Against default WISER at 70.6\,s/query on CIRCO, \methodName{} achieves higher CIRCO mAP@5 (41.80 vs.\ 36.53) at a $23.5\times$ lower latency, and spans a $3.8\times$--$23.5\times$ speedup across WISER operating points in Table~\ref{tab:wiser_operating_points}.

\section{Conclusion}
\label{sec:conclusion}

In this paper, we introduce \methodName{}, a training-free framework for composed image retrieval that addresses the \emph{intent execution gap} by routing inferred edit constraints to a fixed pool of typed retrieval skills and combining their scores with explicit attract/repel signs at ranking time. Across three benchmarks and three CLIP backbones, \methodName{} improves the primary metrics by 2.8 to 7.9 points over the prior training-free state of the art without model-parameter updates; selective skill routing outperforms all-on and random activation, replacing the GPT-4o planner across MLLMs varies CIRR R@1 within 0.61 points of the default without retraining, and pairing \methodName{} with a multimodal reranker adds a further 2.07 average R@10 gain on FashionIQ.

\label{page:mainend}
\clearpage
\begin{ack}
This work was supported by the National Natural Science Foundation of China (Grant No. 62572465).
The authors declare no additional funding or competing financial interests beyond the support and affiliations disclosed in this paper.
% Confirmed by Yuanmin in this task on 2026-10-23.
\end{ack}

\bibliographystyle{plainnat}
\bibliography{egbib}
\clearpage
\appendix
\section{Implementation Details}
\label{app:impl}

This appendix describes the dataset protocols, scoring operators, and implementation settings. The evaluation configuration is \texttt{configs/final\_skillcir.yaml}.

\subsection{Datasets}
\label{app:datasets}

\paragraph{FashionIQ~\citep{fashioniq}.} Fine-grained fashion attribute editing with three category subsets: Shirt (2038 query / 6346 gallery), Dress (2017 / 3817), and Toptee (1961 / 5373). Evaluated on the val split with Recall@\{10, 50\}.

\paragraph{CIRR~\citep{cirr}.} General-domain composed retrieval with 4,148 test queries and 2,315 gallery images drawn from NLVR$^2$~\citep{suhr2018corpus}. Evaluated on the test split via the official server at \url{https://cirr.cecs.anu.edu.au/}; metrics: Recall@\{1, 5, 10\} and Recall$_{\text{Subset}}$@\{1, 2, 3\}.

\paragraph{CIRCO~\citep{searle}.} Open-domain composed retrieval with 800 test queries and 123K+ gallery images derived from MS-COCO. Multiple ground-truths per query mitigate false negatives. Evaluated on the test split via the official server at \url{https://circo.micc.unifi.it/}; metric: mAP@\{5, 10, 25, 50\}.

\subsection{Models and Hardware}

\paragraph{CLIP backbone.} The default retriever is frozen OpenCLIP ViT-bigG-14 (LAION-2B, \texttt{laion2b\_s39b\_b160k} checkpoint). It uses $224 \times 224$ images and 1280-dimensional embeddings. The backbone for each reported comparison is identified in the result tables.

\paragraph{MLLM engines.} GPT-4o~\citep{openai2024gpt4o} is the default planner, with decoding temperature set to 0. Planner substitutions use Claude Opus 4.6~\citep{claude2025}, GPT-4.1~\citep{openai2025gpt41}, and Qwen3-VL~\citep{qwen3vl2025}. The planner produces the target description used by TextSkill. API responses are cached for reuse across retrieval runs.

\paragraph{Text-to-image generation.} GenSkill uses GPT-image-1 via API. Generated images are cached to disk (one image per query), eliminating redundant generation across runs.

\paragraph{Hardware and timing.} The inference hardware is specified in \S\ref{sec:exp}. Gallery scoring and post-processing use a single GPU. The cache-enabled latency reuses gallery embeddings and generated visual hypotheses. A first-time GenSkill image-generation call is excluded from that latency and is required when the selected hypothesis is not cached.

\subsection{Post-Processing Configurations}

The dataset-specific post-processing settings are selected on the 50K MegaPairs development pool (\S\ref{sec:skillpool}) and held fixed for evaluation; no benchmark split is used for selection. FashionIQ uses DBA, CIRR uses a top-1 tiebreaker, and on CIRR PatchVerify and CPM operate on the top 10 candidates.

The verification contributions in Eq.~\ref{eq:retrieval} are $\Pi(c\mid q)=\alpha_P s_{\mathrm{local}}(c\mid q)$ and $\Gamma(c\mid q)=\alpha_C s_{\mathrm{cpm}}(c \mid q)$, with fixed dataset-specific coefficients $\alpha_P$ and $\alpha_C$, using the operator scores in Eqs.~\ref{eq:patchmax} and~\ref{eq:cpm}. These dataset-specific post-processing settings are separate from the fixed signs in skill composition.

\paragraph{DBA details.} Database-side Augmentation smooths the gallery manifold by averaging each L2-normalized gallery embedding $\Psi_I(c)$ with its $N$ nearest neighbors:
$\tilde{\Psi}_I(c) = \text{L2-normalize}\!\left(\Psi_I(c) + \beta \cdot \frac{1}{N} \sum_{j \in \text{NN}_N(c)} \Psi_I(j)\right)$.
Parameters: $N = 10$, $\beta = 0.3$. Applied to FashionIQ only, where gallery items cluster tightly by category in CLIP space. In post-hoc measurements with the frozen configuration, DBA improves FashionIQ average R@10 by $+1.85$ points across subsets ($+1.75$ to $+1.94$), and is neutral to slightly negative on CIRR and CIRCO, whose galleries span diverse visual domains.

\paragraph{Tiebreaker.} For CIRR, when the margin between the top-1 and top-2 candidates is below $\tau = 0.05$, InstSkill provides a disambiguation boost of 0.3. This resolves ambiguous top-1 rankings where the composite score does not strongly prefer either candidate.

\subsection{Skill Activation}

The planner activates skills conditionally per query (\S\ref{sec:planner}). Appendix~\ref{app:skill_activation_rates} reports per-skill activation rates for each benchmark.

\subsection{Prompt Templates}

The target-description scaffold asks the MLLM to observe reference attributes, analyze the instruction, and describe the target. The full planner extends this scaffold with edit decomposition and skill selection, producing the fields shown in Appendix~\ref{app:planner_schema}. A caption-only output by itself does not specify a skill route.

\subsection{Full Skill Pool with Implementation Details}
\label{app:skill_pool_full}

Table~\ref{tab:app_skill_pool_full} reports the complete Skill Pool with implementation details (purpose, evidence channel, encoder).

\begin{table}[!htbp]
\centering
\small
\setlength{\tabcolsep}{4pt}
\renewcommand{\arraystretch}{0.95}
\caption{Full \methodName{} Skill Pool with implementation details. Skill families and roles are summarized inline in \S\ref{sec:skillpool}.}
\label{tab:app_skill_pool_full}
\begin{tabular}{l>{\raggedright\arraybackslash}p{6.4cm}>{\raggedright\arraybackslash}p{4.0cm}}
\toprule
\textbf{Skill} & \textbf{Purpose / why it is needed} & \textbf{Implementation} \\
\midrule
\multicolumn{3}{l}{\emph{Hypothesis family ($\sigma_k = +1$, attract candidates toward the target)}} \\
TextSkill   & Describe the edited target. Anchors retrieval to the post-edit semantics that caption-based pipelines rely on. & Planner-produced target description (\S\ref{sec:planner}); CLIP text--image cosine. \\
InstSkill   & Anchor the raw modification text. Preserves the user's literal phrasing when MLLM rewriting drifts away from the original intent. & Modification text encoded directly; CLIP text--image cosine. \\
GenSkill    & Provide a visual hypothesis. Recovers details that text under-specifies for complex or compositional edits. & GPT-image-1 generated target hypothesis; CLIP image--image cosine. \\
RefSkill    & Preserve unchanged reference content. Counters the tendency of caption-based retrieval to drift away from the reference identity. & Reference image combined with a preservation gloss; CLIP cosine. \\
\midrule
\multicolumn{3}{l}{\emph{Removal and scene constraints}} \\
EntityNeg   & Suppress entities marked for removal. Without negative evidence, removed entities frequently still appear in top-ranked candidates. & Negative phrase; CLIP text--image cosine, sign-inverted in Eq.~\ref{eq:composition}. \\
SceneSkill  & Score individual scene and relation requirements. & Fixed component signs: positive for required relations/viewpoints, negative for must-avoid content/negative relations. \\
\bottomrule
\end{tabular}
\end{table}

\subsection{Verification Operator Equations}
\label{app:verification_equations}

\texttt{PatchVerify} decomposes the local score over the $4 \times 4$ crop grid $\{c^{(p)}\}_{p=1}^{16}$ into positive (must-contain phrases $\Phi^+(q)$) and negative (must-avoid phrases $\Phi^-(q)$) channels:
\begin{equation}
\label{eq:patchmax}
s_{\text{local}}(c \mid q) = \tfrac{1}{|\Phi^+(q)|}\!\sum_{\phi \in \Phi^+(q)}\!\max_p \cos(\Psi_T(\phi),\Psi_I(c^{(p)})) - \lambda_{\text{neg}}\!\max_{\phi \in \Phi^-(q)}\!\max_p \cos(\Psi_T(\phi),\Psi_I(c^{(p)})).
\end{equation}
Here, $\Psi_I$ and $\Psi_T$ denote the CLIP image and text encoders with cosine similarity $\cos(\cdot,\cdot)$. The positive term averages the strongest crop match for each required phrase, while the negative term penalizes the strongest match to a forbidden phrase. These are soft similarity scores and do not guarantee the presence or absence of an attribute.

\paragraph{CPM detail.}
\begin{equation}
\label{eq:cpm}
s_{\text{cpm}}(c \mid q) = \sum_{\phi \in \Phi^{\text{add}}(q)} \bigl[a_\phi(c) - a_\phi(I_r)\bigr] + \sum_{\phi \in \Phi^{\text{remove}}(q)} \bigl[a_\phi(I_r) - a_\phi(c)\bigr],
\end{equation}
where $a_\phi(I) = \max_p \cos\bigl(\Psi_T(\phi), \Psi_I(I^{(p)})\bigr)$ is the strongest patch activation of phrase $\phi$ in image $I$, and $\Phi^{\text{add}}(q)$, $\Phi^{\text{remove}}(q)$ are the \emph{add} and \emph{remove} phrase sets from the cached edit parse.
For a fixed query, the reference-image terms $a_\phi(I_r)$ are constant over candidates and therefore leave the ordering induced by this score unchanged among the verified top-$K$ candidates. The candidate terms favor stronger add-phrase activation and weaker remove-phrase activation, without enforcing a hard candidate--reference inequality.

\section{Extended Results}
\label{app:results}

This appendix provides the skill-induction audit, uncertainty estimates, planner diagnostics, engine substitutions, and efficiency measurements. It also describes the additional comparison protocols and presents further retrieval examples.

\subsection{Component Ablations and Skill-Induction Audit}
\label{app:perskill_evidence}
% Compatibility aliases: superseded duplicate tables now point to this subsection.
% Main ablations and engine substitutions use tab:per_skill_main.
\label{tab:per_skill_ablation}
\label{tab:app_score_norm}
\label{tab:app_incremental}

\paragraph{Component ablations.} Table~\ref{tab:per_skill_main} compares component removal, routing, and signed composition under the main evaluation protocol. Each removal is evaluated within the full system.

\paragraph{Intent-stratified skill induction.}
\label{app:megapairs_audit_table}
Table~\ref{tab:app_megapairs_audit} summarizes the largest R@10 decrease for each intent group in the 50K MegaPairs development pool. The decreases use full-pool performance minus performance after skill removal, following the retention criterion in \S\ref{sec:skillpool}. Figure~\ref{fig:skill_audit}(b) shows the conditional-skill matrix with TextSkill active, while this table also considers TextSkill removal. TextSkill contributes most strongly to attribute edits, GenSkill to additions, EntityNeg to removals, RefSkill to preservation, and SceneSkill to relation and scene edits.

% Source: supplied author rebuttal, PDF pp.9--10. The full conditional-skill
% conditional-skill matrix was confirmed by the author on 2026-11-02.
\begin{table}[!htbp]
\centering
\small
\caption{Largest R@10 decrease after skill removal within each intent group of the 50K MegaPairs pool. Decreases use full minus removed performance.}
\label{tab:app_megapairs_audit}
\begin{tabular}{llr}
\toprule
Intent & Removed skill & R@10 decrease \\
\midrule
Attribute & TextSkill & 3.5 \\
Add & GenSkill & 3.0 \\
Remove & EntityNeg & 3.2 \\
Preserve & RefSkill & 3.5 \\
Relation & SceneSkill & 2.8 \\
Scene/global & SceneSkill & 3.0 \\
\bottomrule
\end{tabular}
\end{table}

\subsection{Uncertainty and Planner Diagnostics}
\label{app:significance_failure}
\label{app:planner_diagnostic}
% Compatibility alias for the removed projected failure-count table.
\label{tab:failure_modes}

\paragraph{Bootstrap intervals.} Table~\ref{tab:app_bootstrap} gives 95\% bootstrap confidence intervals for FashionIQ category R@10, using 1000 resamples, the percentile method, and seed 42. The intervals quantify evaluation-set variability for \methodName{}. Differences against the matching ViT-G/14 WISER results are descriptive comparisons with published point estimates; the FashionIQ category average has no interval.

\begin{table}[!htbp]
\centering
\small
\caption{Single-system bootstrap 95\% intervals for \methodName{} on FashionIQ. Differences use matching G/14 WISER results and are descriptive. A dash denotes an unavailable interval.}
\label{tab:app_bootstrap}
\begin{tabular}{llrrrr}
\toprule
Dataset & Metric & \methodName{} & 95\% CI & WISER & Difference \\
\midrule
FIQ shirt & R@10 & 53.39 & [51.13, 55.40] & 45.98 & $+7.41$ \\
FIQ dress & R@10 & 47.94 & [45.81, 50.17] & 38.57 & $+9.37$ \\
FIQ toptee & R@10 & 56.20 & [54.05, 58.29] & 49.21 & $+6.99$ \\
FIQ average & R@10 & 52.51 & --- & 44.59 & $+7.92$ \\
\bottomrule
\end{tabular}
\end{table}

\paragraph{Failure categories.} Visual distractors are a recurring failure mode: a candidate can resemble the reference while missing an edited attribute, removal requirement, or relation. The qualitative examples in Figures~\ref{fig:qualitative} and~\ref{fig:qualitative_app} show how separate evidence channels distinguish these partial matches. Query construction, skill selection, and verification can each affect the final ranking.

\begin{table}[!htbp]
\centering
\small
\caption{EntityNeg diagnostic on CIRR. The activation denominator is the independently annotated non-removal subset. The two removal-group recall values compare different query subsets.}
\label{tab:entityneg_diagnostic}
\begin{tabular}{p{0.70\linewidth}r}
\toprule
Diagnostic & Result \\
\midrule
Active among queries annotated as not involving removal & 138/2,886 (4.8\%) \\
R@1 on removal-type queries, EntityNeg active & 48.60 \\
R@1 on removal-type queries, EntityNeg inactive & 39.86 \\
\bottomrule
\end{tabular}
\end{table}

\paragraph{EntityNeg activation.} We examine EntityNeg activation using a fixed six-intent rubric. Claude Opus 5~\citep{claudeopus5} provides the primary labels and Claude Fable 5~\citep{claudeopus5} independently labels the same queries, with mean intent-set Jaccard agreement of 0.89. Four authors inspect a stratified subset and representative disagreements. This produces model-assisted labels with author quality control for the diagnostic in Table~\ref{tab:entityneg_diagnostic}, which uses CIRR val because it requires per-query labels.
% the supplied rebuttal, not new annotation or inspection done in this revision.

The 4.8\% rate measures activation on queries labeled as non-removal. On removal queries, the active and inactive groups differ by 8.74 R@1 points. These groups contain different queries, so the difference is observational. The controlled all-skills and random-mask ablations in Table~\ref{tab:per_skill_main} complement this diagnostic by directly changing the activation policy.

\subsection{Planner and Generator Substitutions}
\label{app:generalization}

Table~\ref{tab:engine_generalization} reports the planner substitutions. The generator substitutions in Table~\ref{tab:app_gen_oss} retain the same retrieval backbone.

\paragraph{GenSkill generators.} Table~\ref{tab:app_gen_oss} replaces GPT-image-1 with FLUX.1 Kontext~\citep{flux_dev} or SDXL-Turbo~\citep{sdxl_turbo}. The CIRR R@1 differences are $-0.21$ and $-1.43$ points, respectively.

\paragraph{GPT-image-2 substitution.} On a 200-query CIRR val pilot, replacing GPT-image-1 with GPT-image-2-0421-global improves gen-only ensemble R@10 by 2.50 points. In the full pipeline, the replacement lowers CIRR R@1 by 0.79 and CIRCO mAP@5 by 1.15 (Table~\ref{tab:app_gpt_image_2}). The two settings show that a gain in visual-hypothesis retrieval need not carry through composition and verification. The main configuration uses GPT-image-1.

\begin{table}[!htbp]
\centering
\small
\caption{Full-pipeline generator comparison. Differences are GPT-image-2 minus GPT-image-1.}
\label{tab:app_gpt_image_2}
\begin{tabular}{lrrr}
\toprule
Metric & GPT-image-1 & GPT-image-2 & Difference \\
\midrule
CIRR R@1 & 49.06 & 48.27 & $-0.79$ \\
CIRR R@5 & 80.17 & 79.02 & $-1.15$ \\
CIRR R@10 & 88.64 & 87.99 & $-0.65$ \\
CIRR subset R@1 & 77.42 & 76.11 & $-1.31$ \\
CIRCO mAP@5 & 41.80 & 40.65 & $-1.15$ \\
\bottomrule
\end{tabular}
\end{table}

\subsection{Efficiency and Skill Activation}
\label{app:efficiency_activation}

\paragraph{Cache-enabled latency.} Table~\ref{tab:latency_breakdown} decomposes the 3.0~s/query CIRR latency averaged over a 100-query trace. The timing includes the planner call, query-side encoding, score composition, and conditional top-10 verification. Gallery embeddings and generated hypotheses are cached; first-time GenSkill image generation adds to this cost and is reported separately here: an uncached query requires one additional GPT-image-1 call only when GenSkill is active, which occurs on 18\%, 62\%, and 74\% of FashionIQ, CIRR, and CIRCO queries (Table~\ref{tab:skill_activation}). Verification is active on approximately 60\% of the profiled CIRR queries, and its latency is averaged over the full trace.

\begin{table}[!htbp]
\centering
\small
\caption{Per-query latency for the cache-enabled SkillCIR base path. Cold GenSkill image generation is excluded.}
\label{tab:latency_breakdown}
\begin{tabular}{lr>{\raggedright\arraybackslash}p{0.43\linewidth}}
\toprule
Component & Seconds & Scope \\
\midrule
MLLM planner & 1.80 & One target-description and skill-plan call \\
CLIP encoding & 0.40 & Active query channels, with cached gallery features \\
Signed composition & 0.05 & Full-gallery score fusion \\
Conditional verification & 0.70 & Top-$K$ PatchVerify/CPM, amortized over queries \\
Other & 0.05 & I/O and post-processing \\
\midrule
Total & 3.00 & Cache-enabled base path \\
\bottomrule
\end{tabular}
\end{table}

\paragraph{WISER operating points.} The additional profiling uses the same single-GPU hardware and batch-size setting across the compared systems, with retrieval quality evaluated under the ViT-bigG/14 CIRCO protocol. Table~\ref{tab:wiser_operating_points} separates editing, candidate verification, and conditional refinement. The latency-oriented setting uses SDXL-Turbo and $K=10$ candidates per branch. The balanced setting uses BAGEL with 10 diffusion steps and $K=50$ per branch. The default accuracy-oriented setting uses default BAGEL with $K=50$ per branch. Refinement costs are amortized over all profiled queries.

\begin{table}[!htbp]
\centering
\small
\setlength{\tabcolsep}{4pt}
\caption{WISER operating points: CIRCO accuracy and profiled latency in seconds/query. Ratios use \methodName{}'s cache-enabled 3.0~s CIRR reference, excluding cold GenSkill generation.}
\label{tab:wiser_operating_points}
\begin{tabular}{lrrrrrr}
\toprule
WISER setting & Editing & Verify & Refine & Total & mAP@5 & Ratio \\
\midrule
Latency-oriented & 0.2 & 8.3 & 2.9 & 11.4 & 29.47 & $3.8\times$ \\
Balanced & 7.1 & 24.6 & 9.4 & 41.1 & 32.91 & $13.7\times$ \\
Default & 35.7 & 21.3 & 13.6 & 70.6 & 36.53 & $23.5\times$ \\
\bottomrule
\end{tabular}
\end{table}

The balanced and latency-oriented WISER settings reduce total latency while lowering mAP@5 by 3.62 and 7.06 points relative to its default. The balanced configuration reduces BAGEL diffusion steps at the same $K=50$, whereas the latency-oriented configuration changes both the generator and the per-branch depth to $K=10$. The default comparison is 41.80 versus 36.53 mAP@5 at 3.0 versus 70.6~s/query under the stated cache conditions. The latency ratios range from 3.8 to 23.5 depending on the WISER setting.

The WISER decomposition further locates the runtime costs. Its default configuration spends 35.7 seconds on editing, 21.3 on candidate verification, and 13.6 on amortized refinement. Verification and refinement together account for 34.9 seconds. In the fastest configuration, those two stages still account for 11.2 of the total 11.4 seconds. Candidate-wise verification and refinement therefore remain substantial costs even with faster image generation.

\paragraph{Cross-method context.} Table~\ref{tab:latency_context} summarizes the broader configuration-level comparison. The timing values are approximate; the \methodName{} entry uses the cache-enabled CIRR trace above, while the accuracy column reports CIRCO mAP@5.

\begin{table}[!htbp]
\centering
\small
\caption{Additional accuracy--latency context. Latencies are approximate seconds/query and are configuration-specific. The \methodName{} timing excludes first-time GenSkill generation.}
\label{tab:latency_context}
\begin{tabular}{lrr}
\toprule
Method & Latency (s/query) & CIRCO mAP@5 \\
\midrule
LinCIR & 0.01 & 19.71 \\
CIReVL & 1 & 26.77 \\
OSrCIR & 0.8 & 30.47 \\
G-MIXER & 0.94 & 31.79 \\
WISER & 70 & 36.53 \\
\methodName{} & 3 & 41.80 \\
\bottomrule
\end{tabular}
\end{table}

\paragraph{Activation rates.}
\label{app:skill_activation_rates}
Table~\ref{tab:skill_activation} reports the fraction of queries activating each conditional skill. Including the always-active TextSkill gives mean active-skill counts of 2.61 on FashionIQ and 3.07 on both CIRR and CIRCO. CIRR and CIRCO have different skill mixtures despite their equal mean count. FashionIQ activates RefSkill most frequently, and CIRCO activates SceneSkill more often than the other datasets. Activation also follows the query intents. On CIRR, EntityNeg activates on 45\% of removal-type queries (including explicit removal and replacement instructions) versus 2--4\% of attribute-, add-, and relation-tagged queries; because some substitutions can be resolved through positive target evidence, this is an activation statistic rather than a gate-recall estimate. On CIRCO, removal-tagged queries activate the must-avoid and negative-relation SceneSkill components on 89\% and 98\% of queries, versus 14\% and 31\% of attribute-tagged queries.

\begin{table}[!htbp]
\centering
\small
\setlength{\tabcolsep}{5pt}
\caption{Conditional-skill activation rates. The mean count includes TextSkill, which is active on every query.}
\label{tab:skill_activation}
\begin{tabular}{lrrrrrr}
\toprule
Dataset & Inst & Gen & Ref & ENeg & Scene & Mean count \\
\midrule
FashionIQ & 0.46 & 0.18 & 0.92 & 0.04 & 0.01 & 2.61 \\
CIRR & 0.71 & 0.62 & 0.34 & 0.18 & 0.22 & 3.07 \\
CIRCO & 0.55 & 0.74 & 0.21 & 0.16 & 0.41 & 3.07 \\
\bottomrule
\end{tabular}
\end{table}

Within the model-labeled intent groups, EntityNeg activates on 45\% of CIRR removal-type queries and on 2--4\% of attribute-, addition-, or relation-tagged queries. On CIRCO, must-avoid and negative-relation channels activate on 89\% and 98\% of removal-tagged queries, compared with 14\% and 31\% of attribute-tagged queries. The tags serve as behavioral groupings. These activation rates do not measure gate recall, since a successful replacement may not require an explicit negative channel.

\subsection{Additional Comparisons}
\label{app:additional_protocols}

\paragraph{Refined benchmarks.} The Refined-CIRR and Refined-FashionIQ benchmarks are introduced by CoLLM~\citep{huynh2025collm}. Our comparisons use the same frozen OpenCLIP ViT-bigG/14 checkpoint for OSrCIR, WISER, and \methodName{}, without optimizing model parameters on annotated CIR triplets. Refined-CIRR uses its complete validation split and hard-target Recall. Refined-FashionIQ reports category-averaged R@10 and R@50. We process the refined modification texts afresh, with separate caches from the original-query evaluations.

Table~\ref{tab:refined} reports the full refined-benchmark comparison.

\begin{table}[!htbp]
\centering
\caption{Refined-benchmark comparisons with a matched training-free ViT-bigG/14 setup. Refined-CIRR uses its full validation split and hard-target recall. Refined-FashionIQ reports category-averaged recall. Modification texts are processed afresh.}
\label{tab:refined}
\small
\setlength{\tabcolsep}{7pt}
\begin{tabular}{lrrrrr}
\toprule
& \multicolumn{3}{c}{Refined-CIRR} & \multicolumn{2}{c}{Refined-FashionIQ} \\
\cmidrule(lr){2-4}\cmidrule(lr){5-6}
Method & R@1 & R@10 & R@50 & R@10 & R@50 \\
\midrule
\greycell OSrCIR & \greycell 52.3 & \greycell 88.5 & \greycell 97.0 & \greycell 55.2 & \greycell 74.5 \\
\greycell WISER & \greycell 61.4 & \greycell 92.9 & \greycell 98.1 & \greycell 60.5 & \greycell 78.0 \\
\greycell \textbf{\methodName{}} & \greycell 67.3 & \greycell 94.8 & \greycell 98.7 & \greycell 66.0 & \greycell 83.2 \\
\bottomrule
\end{tabular}
\end{table}

\paragraph{Matched TextSkill and reranking controls.} TextSkill-only retains the corresponding query representation and retrieval protocol while disabling conditional skills and verification. On FashionIQ, both candidate paths use Qwen3-VL-Reranker-8B~\citep{qwen3vlretrieval2026} with identical candidate-pool size, prompt, and inference settings. The stacked implementation has a peak GPU-memory footprint of 17.5~GB and is evaluated separately from the 3.0~s cache-enabled base path. Each TextSkill-only control is paired with the full system under the same benchmark and protocol.

\subsection{Extended Qualitative Comparison}
\label{app:qualitative_extra}

\begin{figure}[!htbp]
\centering
\includegraphics[width=0.94\textwidth]{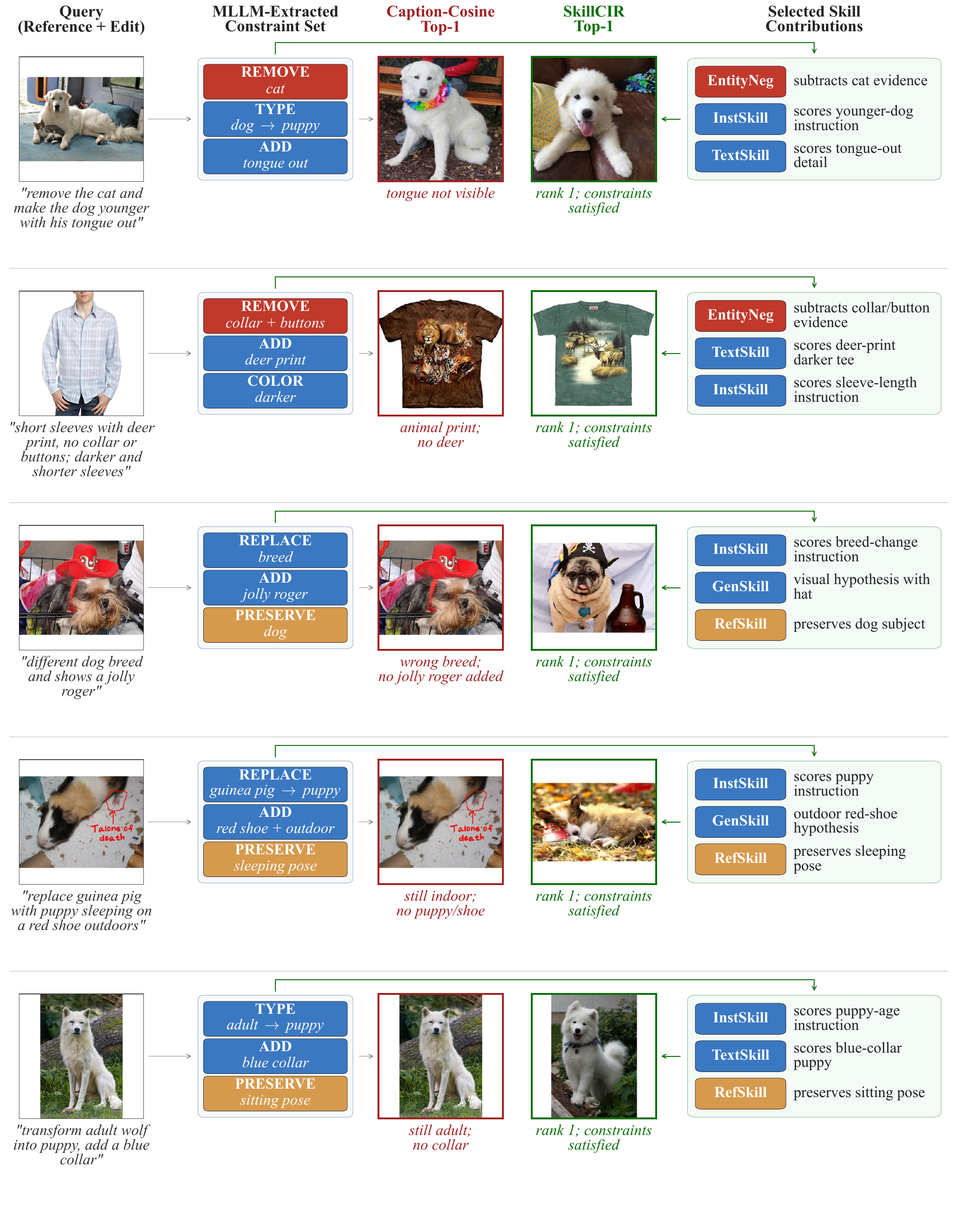}
\caption{Top-1 qualitative comparisons on CIRR, FashionIQ, and CIRCO, covering five edit types. The figure highlights selected skill contributions; TextSkill is active for every query.}
\label{fig:qualitative_app}
\end{figure}

Figure~\ref{fig:qualitative_app} adds five selected examples to Figure~\ref{fig:qualitative}. They span attribute change, removal, type change, addition, and replacement. Each row shows the reference image, modification, top-ranked candidates, and selected skill contributions. The comparisons show how the channels address attribute, removal, and preservation requirements.

\section{Design-Space Exploration}
\label{app:design_space}

This appendix summarizes post-hoc design comparisons on skill composition, routing, and verification. They were run on the benchmarks after the configuration had been selected on the 50K MegaPairs pool and frozen, and are reported for analysis only. Table~\ref{tab:app_design_summary} groups the 170+ runs by design choice. Table~\ref{tab:app_killed} describes the alternatives that were not retained. The comparisons use the development baseline and metric associated with each design choice.

\subsection{Experiment Summary by Category}

Table~\ref{tab:app_design_summary} groups these comparisons. The categories use different metrics and baselines, so they are not ranked by a shared gain column. The retained inference configuration is defined in Sections~\ref{sec:composition}--\ref{sec:verification} and Appendix~\ref{app:impl}. Historical score-calibration sweeps are not included as an additional term in that configuration.

\begin{table}[!htbp]
\centering
\small
\caption{Post-hoc design categories. The final inference configuration is specified separately from these exploratory comparisons.}
\label{tab:app_design_summary}
\begin{tabular}{p{0.62\linewidth}r}
\toprule
Design category & Reported settings \\
\midrule
Prompt templates and chain-of-thought variants & 20+ \\
Hard routing and discrete skill selection & 35+ \\
Skill-pool composition & 25+ \\
Score-calibration sweeps & 10+ \\
PatchVerify local matching & 15+ \\
Counterfactual Presence Matching & 10+ \\
Database augmentation & 5+ \\
Tiebreaking & 5+ \\
Soft intent modulation & 15+ \\
Embedding-space fusion & 10+ \\
Score normalization & 5+ \\
\bottomrule
\end{tabular}
\end{table}

\subsection{Alternatives Not Retained}

Table~\ref{tab:app_killed} records alternatives to the retained composition rules, routing strategy, and skill library. Skill-pool construction uses the external MegaPairs sample. Dataset-specific post-processing settings are also selected on this MegaPairs sample, as described in Appendix~\ref{app:impl}. 

\begin{table}[!htbp]
\centering
\caption{Alternatives not retained. Counts refer to the reported design comparisons. Numerical observations specify their own metric.}
\label{tab:app_killed}
\footnotesize
\renewcommand{\arraystretch}{0.94}
\begin{tabular}{@{}>{\raggedright\arraybackslash}p{3.8cm}c>{\raggedright\arraybackslash}p{7.0cm}@{}}
\toprule
Direction & Expts & Observation \\
\midrule
Prompt optimization (templates, CoT structure, system prompts) & 20+ & Additional variants gave limited gains. The 13--28 R@10 gap to a per-query oracle indicates variation across prompts, but does not identify the cause of the ensemble's errors. \\
\addlinespace[1pt]
Hard routing (primitive-based skill selection, fixed presets, confidence gates) & 35+ & Mixed queries can require several evidence channels. The retained planner allows multi-label skill selection (\S\ref{sec:planner}). \\
\addlinespace[1pt]
Soft intention modulation ($\lambda > 0$ in the per-skill score) & 15+ & The best setting improved pre-verification CIRR R@1 by 1.60 points. It gave no further gain after verification; the main configuration uses fixed composition. \\
\addlinespace[1pt]
Always-active RefSkill (general-domain queries) & 5+ & The tested reference-preservation setting gave little gain on general-domain queries whose targets can be visually dissimilar to the reference (\textit{e.g.,} dog $\to$ pirate-pug). \\
\addlinespace[1pt]
DeltaSkill (compositional queries) & 5+ & Delta embeddings ($\Psi_T(\text{target}) - \Psi_T(\text{reference})$) gave little improvement on the tested compositional queries. \\
\addlinespace[1pt]
Reciprocal Rank Fusion (RRF) & 5+ & The tested rank-fusion variant underperformed the signed-score baseline. Its gain depended on the evaluation configuration. \\
\addlinespace[1pt]
OR / AND / NOT skill algebra in embedding space & 5+ & The tested operators gave limited gains. This comparison does not establish that all embedding-space combinations are less expressive. \\
\addlinespace[1pt]
Auxiliary skill candidates (\textit{e.g.,} EditSkill that scores against an MLLM-edited image, GenEnsemble that averages multiple GenSkill samples) & 10+ & Each provided insufficient incremental value over the six-skill pool to justify the added complexity. \\
\addlinespace[1pt]
Lazy scheduling (deferred skill execution by predicted utility) & 5+ & The tested scheduling rules reduced accuracy. The available comparison does not isolate whether the loss came from inaccurate utility prediction or another scheduling effect. \\
\addlinespace[1pt]
Z-score normalization across skill scores & 5+ & Z-score normalization reduced FashionIQ R@10 by 3.2 points in the tested configuration. It was not retained. \\
\bottomrule
\end{tabular}
\end{table}

\subsection{Scope of Score-Space Composition}

Score-space composition provides an explicit interface for inspecting and combining the selected evidence channels. For normalized query and gallery vectors, a linear signed cosine sum is algebraically equivalent to a signed sum of query vectors: $\sum_k \sigma_k\langle u_k,v_c\rangle=\langle\sum_k\sigma_k u_k,v_c\rangle$. Thus, linear score fusion alone has no general expressivity advantage over signed embedding fusion. The embedding-space fusion in Figure~\ref{fig:analysis}(b) ($-0.52$ CIRR R@1) instead averaged the CLIP embeddings of the active skills without signs before computing similarity, so it is not the signed sum above. The interface remains useful for reporting each channel's contribution and combining it with crop-based verification, whose max operations are nonlinear. The benefit of this design is an explicit skill interface that supports channel inspection and nonlinear verification.

\section{Planner Prompt and Skill Details}
\label{app:planner_prompt}

\subsection{Planner Prompt and Output Schema}
\label{app:planner_schema}

The planner (\S\ref{sec:planner}) receives a natural-language skill menu and produces the plan $(\mathcal{I}(q), \mathcal{A}(q), T_t)$. Skill selection is multi-label, allowing overlapping evidence channels to support the same query. The schema below is an excerpt of the core routing and target-description fields.

\noindent\begin{minipage}{\linewidth}
\paragraph{Skill pool menu.}\mbox{}\par
\begin{lstlisting}[basicstyle=\scriptsize\ttfamily,breaklines=true,frame=single]
You can activate any subset of the following retrieval skills:

- TextSkill: scores a candidate against the target description.
  Use for: any query (always activate).
- InstSkill: scores a candidate against the raw modification text.
  Use for: instruction-anchored queries where the rewrite may drift.
- GenSkill: generates a visual hypothesis and scores image-to-image.
  Use for: queries with rich attribute or compositional details.
- RefSkill: scores similarity to the reference image
  combined with a preservation gloss.
  Use for: local edits that should keep most of the reference.
- EntityNeg: subtracts evidence of removed entities (sigma = -1).
  Use for: queries containing "remove", "without", "no <X>", etc.
- SceneSkill: decomposes the target into scene-level components.
  Required relations/viewpoints have positive signs; must-avoid
  content and negative relations have negative signs.
  Use for: queries that change relations, viewpoint, or scene.
\end{lstlisting}
\end{minipage}\par\smallskip

\noindent\begin{minipage}{\linewidth}
\paragraph{Core output fields.}\mbox{}\par
\begin{lstlisting}[basicstyle=\scriptsize\ttfamily,breaklines=true,frame=single]
{
  "thoughts": "<chain-of-thought reasoning>",
  "intents": [<subset of {attribute, add, remove, preserve,
                          relation, scene}>],
  "active_skills": [<subset of {TextSkill, InstSkill, GenSkill,
                                RefSkill, EntityNeg, SceneSkill}>],
  "target_description": "<one-sentence post-edit description>",
  "entities_to_remove": [...],    // populated if EntityNeg activated
  "preservation_gloss": "..."     // populated if RefSkill activated
}
\end{lstlisting}
\end{minipage}\par\smallskip

\paragraph{Scoring inputs.}
TextSkill encodes the target description, InstSkill encodes the original modification, RefSkill encodes the reference image combined with the preservation gloss, and GenSkill encodes the generated target hypothesis. EntityNeg uses removal phrases from the planner and the extraction rules in \S\ref{app:entity_extraction}. SceneSkill scores the typed scene and relation phrases defined in \S\ref{sec:skillpool}. PatchVerify uses must-contain ($\Phi^+(q)$) and must-avoid ($\Phi^-(q)$) phrases, while CPM uses the add ($\Phi^{\text{add}}(q)$) and remove ($\Phi^{\text{remove}}(q)$) phrase sets of the cached edit parse (Appendix~\ref{app:verification_equations}). These scorer-specific phrase inputs are separate from the routing fields shown in the excerpt. Adding a skill requires an executable scorer over gallery candidates, a menu/schema entry, and an external marginal-contribution audit before the library is frozen. No planner or retriever parameters are updated. The recorded plan makes the selected evidence channels available for inspection.

\noindent\begin{minipage}{\linewidth}
\paragraph{Example completion.}
For the query of \S\ref{sec:planner} (reference: stingray on sandy seabed; modification: \emph{``remove the seashells and make the water green''}), the planner returns:
\begin{lstlisting}[basicstyle=\scriptsize\ttfamily,breaklines=true,frame=single]
{
  "thoughts": "The reference shows a stingray on a sandy
   seabed with scattered seashells in blue water. The
   instruction asks to remove the seashells (negation) and
   recolor the water to green (attribute). The stingray and
   the sandy seabed should be preserved. TextSkill anchors
   the recolored target description, EntityNeg handles the
   seashell removal, and RefSkill preserves the stingray
   identity. GenSkill is not needed: the edit is a single
   color change that text already specifies precisely.",
  "intents": ["remove", "attribute", "preserve"],
  "active_skills": ["TextSkill", "EntityNeg", "RefSkill"],
  "target_description": "a stingray underwater in green
                         water without seashells",
  "entities_to_remove": ["seashells"],
  "preservation_gloss": "stingray identity, sandy seabed"
}
\end{lstlisting}
\end{minipage}\par\smallskip

\subsection{Lite vs Full Planner Variants}
\label{app:planner_variants}

The lite scaffold below produces a target description. It does not return the intent labels or activated skills needed for a complete plan. The full scaffold adds these fields. The keyword-router ablation retains the MLLM-generated target description and replaces only skill selection with deterministic rules.

\noindent\begin{minipage}{\linewidth}
\paragraph{Lite scaffold.}\mbox{}\par
\begin{lstlisting}[basicstyle=\scriptsize\ttfamily,breaklines=true,frame=single]
You are an image retrieval expert. Given a reference image
and a modification instruction, produce a concise target
description.

Step 1 - Observe: list the key visual attributes of the
reference (color, pattern, shape, material, style).
Step 2 - Analyze: identify what the modification asks to
change, add, or remove.
Step 3 - Synthesize: write a single-paragraph description
of the target image, incorporating the requested changes
while preserving unmentioned attributes.

Output: {"target_description": "..."}
\end{lstlisting}
\end{minipage}\par\smallskip

\noindent\begin{minipage}{\linewidth}
\paragraph{Full scaffold.}
The full prompt extends the lite version with steps that decompose the modification and explicitly populate the plan fields:
\begin{lstlisting}[basicstyle=\scriptsize\ttfamily,breaklines=true,frame=single]
You are a composed image retrieval expert. Given a reference
image and a complex modification instruction, produce a
structured plan and a target description.

Step 1 - Observe: enumerate visual elements of the reference.
Step 2 - Decompose: break the modification into atomic edits
  (attribute changes, add, remove, spatial/relational, scene).
Step 3 - Activate: choose the active skills from the menu
  whose evidence channel addresses each atomic edit.
Step 4 - Synthesize: write the target description and populate
  entities_to_remove and preservation_gloss as needed.

Output: a structured plan with the routing fields above.
\end{lstlisting}
\end{minipage}\par\smallskip

\subsection{Entity Extraction Heuristic}
\label{app:entity_extraction}

EntityNeg and the negative SceneSkill components require phrases identifying content to suppress. We use the following heuristic alongside the planner's \texttt{entities\_to\_remove} field:

\begin{enumerate}
    \item \textbf{Removal triggers:} ``without'', ``remove'', ``no'', ``exclude'', ``delete'', ``get rid of'' followed by noun phrases.
    \item \textbf{Replacement triggers:} ``replace X with Y'', ``change X to Y'', ``swap X for Y''---the entity $X$ is extracted as the entity to suppress.
    \item \textbf{Negation triggers:} ``not'', ``don't'', ``shouldn't'' followed by noun/adjective phrases.
    \item \textbf{Noun-phrase extraction:} simple regex matching for determiner + adjective* + noun patterns; no dependency parsing or NER models.
\end{enumerate}

The reported inspection of CIRR samples gives approximately 85\% precision for this heuristic. This measures phrase extraction, not the accuracy of the complete skill plan. Incorrect negative phrases can penalize relevant candidates.

\section{Reproducibility}
\label{app:repro}

Reproduction requires the frozen retrieval checkpoint, evaluation configuration, benchmark splits, and cached generative outputs. Caching avoids variation from repeated external-model calls. The code is publicly available at \url{https://github.com/Pter61/skillcir} under the MIT license.

\paragraph{Frozen backbones.}
\begin{itemize}
\item CLIP retrieval encoder: OpenCLIP \texttt{ViT-bigG-14}, weights from \texttt{laion2b\_s39b\_b160k} (public).
\item Planner: the default model in \S\ref{sec:exp}, with Claude Opus 4.6~\citep{claude2025}, GPT-4.1~\citep{openai2025gpt41}, and Qwen3-VL~\citep{qwen3vl2025} substitutions reported separately. The cached target description is used by TextSkill.
\item Text-to-image (GenSkill): GPT-image-1. The cache contains 11{,}426 generated images; a cached image is used only when the planner activates GenSkill for that query.
\end{itemize}

\paragraph{Hardware.}
The inference hardware is specified in \S\ref{sec:exp}. Retrieval uses one GPU, with generative outputs loaded from cache. The cache-enabled latency excludes first-time image generation.

\paragraph{Evaluation entry point.}
The reported runs use a single evaluation harness that loads one frozen configuration per benchmark. Reproduction should preserve the split, checkpoint, cached query outputs, and post-processing settings associated with each reported result. Bootstrap intervals use seed 42 and 1000 resamples.

\paragraph{Closed-model handling.}
MLLM responses and generated images are stored as JSON/PNG under \texttt{tool\_cache/}. Reusing frozen outputs allows retrieval evaluation without live generative-model calls. Fresh generations should be treated as a separate run because model versions and outputs may change.

\paragraph{Determinism.}
Skill signs, fusion settings, and verification operators are fixed for evaluation. Cached generative outputs and the bootstrap seed should be held constant when comparing repeated retrieval runs.

\section{Limitations and Future Work}
\label{app:limitations}

The current framework has the following scope and limitations.

\paragraph{Latency.} The cache-enabled path averages about 3\,s/query, including about 1.8\,s for the planner. It reuses gallery embeddings and generated hypotheses, excluding cold first-time GenSkill generation. This operating point is suited to offline, batched, or exploratory retrieval. API round-trip time and uncached generation limit interactive use. Comparisons with WISER depend on the chosen generation, candidate-depth, and refinement settings.

\paragraph{Fixed skill pool.} The planner selects from six skills frozen before target-benchmark evaluation. Their roles overlap, and mixed queries can activate several channels. A new skill requires an executable scorer, a planner menu/schema entry, and an external marginal-contribution audit. The current library does not cover multi-image queries, temporal video edits, or knowledge-grounded instructions such as finding a country from a hotel image. A tool-backed SearchSkill has been prototyped, but external web evidence can include target or near-target content and changes the closed-gallery protocol. Evaluating this extension requires a separate protocol for external evidence. Automatic skill discovery and confidence-aware resolution among overlapping skills remain future directions.

\paragraph{Pseudo-triplet sample size.} The 50K MegaPairs sample was chosen for the available compute budget. We did not systematically vary its size. Larger samples could expose additional evidence channels for long-tail intents.

\paragraph{Retriever dependence.} The system uses CLIP cosine similarities. Transfer to other retriever families has not been established. Score distributions and local-verification behavior may change with the encoder, so the existing coefficients cannot be assumed to transfer unchanged.

\paragraph{Planner reliability and weighting.} Incorrect intent labels, skill choices, and negative phrases can all affect ranking. The EntityNeg analysis is a model-assisted diagnostic with partial author checks, and its active/inactive subsets do not provide a causal estimate of routing errors. Confidence-aware weighting may help when overlapping skills disagree. The soft intent-modulation sweep improved the pre-verification stage by up to 1.60 CIRR R@1, but gave no additional end-to-end gain after verification.

\paragraph{Verification limits.} Crop similarities can miss small details or activate on visually related content. CPM's reference terms are constant across candidates, so their subtraction alone does not enforce the requested change. The failure categories in Appendix~\ref{app:significance_failure} describe observed retrieval errors and do not identify an unavoidable encoder ceiling.

\section{Broader Impacts}
\label{app:broader_impacts}

\paragraph{Potential applications.} Training-free composed retrieval may be useful for visual search in domains with limited annotated triplets, such as product catalogs and image archives. The recorded skill plan and per-channel scores can help inspect query behavior. Application-specific reliability, including accessibility or medical use, has not been evaluated here.

\paragraph{Risks and mitigations.} Constraint-rich image retrieval could support unwanted surveillance or searches over private galleries. Deployments should obtain appropriate consent, restrict gallery access, and define acceptable query uses. Biases in the planner or generator may affect the target description, visual hypothesis, and retrieved results. GenSkill's generated image is used as retrieval evidence rather than returned as the search result, but remains subject to the generator's content policies. Logs of plans, active skills, and results can support application-specific audits.

\clearpage
\section*{NeurIPS Paper Checklist}

\begin{enumerate}

\begin{samepage}
\item {\bf Claims}
    \item[] Question: Do the main claims made in the abstract and introduction accurately reflect the paper's contributions and scope?
    \item[] Answer: \answerYes{}
    \item[] Justification: The abstract and introduction describe the fixed skill library and its scope. Tables~\ref{tab:main_fiq} and~\ref{tab:main_cirr_circo} support the reported ViT-bigG/14 comparisons, including the 2.77-point CIRR R@5 gain and the 0.48-point R@1 deficit; latency claims state the cache convention and comparator configuration.
\par
\end{samepage}

\begin{samepage}
\item {\bf Limitations}
    \item[] Question: Does the paper discuss the limitations of the work performed by the authors?
    \item[] Answer: \answerYes{}
    \item[] Justification: Appendix~\ref{app:limitations} discusses planner errors, the fixed skill pool, the external sample budget, retriever dependence, verification limits, and uncached generation cost.
\par
\end{samepage}

\begin{samepage}
\item {\bf Theory assumptions and proofs}
    \item[] Question: For each theoretical result, does the paper provide the full set of assumptions and a complete (and correct) proof?
    \item[] Answer: \answerNA{}
    \item[] Justification: The paper presents a retrieval method and empirical evaluation, with no formal theoretical results requiring proofs.
\par
\end{samepage}

    \begin{samepage}
    \item {\bf Experimental result reproducibility}
    \item[] Question: Does the paper fully disclose all the information needed to reproduce the main experimental results of the paper to the extent that it affects the main claims and/or conclusions of the paper (regardless of whether the code and data are provided or not)?
    \item[] Answer: \answerYes{}
    \item[] Justification: Sections~\ref{sec:method}--\ref{sec:exp} and Appendices~\ref{app:impl}, \ref{app:planner_prompt}, and~\ref{app:repro} describe the pipeline, skill pool, planner prompts, composition rule, verification operators, backbones, and evaluation protocols needed to reproduce the main results, and the code is released at \url{https://github.com/Pter61/skillcir}.
\par
\end{samepage}

\begin{samepage}
\item {\bf Open access to data and code}
    \item[] Question: Does the paper provide open access to the data and code, with sufficient instructions to faithfully reproduce the main experimental results, as described in supplemental material?
    \item[] Answer: \answerYes{}
    \item[] Justification: The evaluation benchmarks and retrieval backbone are publicly available and cited. The code is publicly available at \url{https://github.com/Pter61/skillcir} under the MIT license, and Appendices~\ref{app:impl}, \ref{app:planner_prompt}, and~\ref{app:repro} give the configuration, prompts, and cache conventions.
\par
\end{samepage}

\begin{samepage}
\item {\bf Experimental setting/details}
    \item[] Question: Does the paper specify all the training and test details (e.g., data splits, hyperparameters, how they were chosen, type of optimizer) necessary to understand the results?
    \item[] Answer: \answerYes{}
    \item[] Justification: Section~\ref{sec:exp} and Appendix~\ref{app:impl} identify the evaluation splits, backbones, scoring rules, and dataset-specific post-processing settings, which are selected on the external 50K MegaPairs pool rather than on benchmark splits. The method uses frozen models without training or an optimizer; the refined-benchmark and reranking comparisons state their separate protocols.
\par
\end{samepage}

\begin{samepage}
\item {\bf Experiment statistical significance}
    \item[] Question: Does the paper report error bars suitably and correctly defined or other appropriate information about the statistical significance of the experiments?
    \item[] Answer: \answerYes{}
    \item[] Justification: Appendix~\ref{app:significance_failure} reports percentile bootstrap 95\% intervals for FashionIQ category R@10, using 1000 resamples and seed 42. Their evaluation-set scope is explicit: no paired significance test against published baselines is claimed, and unavailable intervals are not supplied.
\par
\end{samepage}

\begin{samepage}
\item {\bf Experiments compute resources}
    \item[] Question: For each experiment, does the paper provide sufficient information on the computer resources (type of compute workers, memory, time of execution) needed to reproduce the experiments?
    \item[] Answer: \answerYes{}
    \item[] Justification: Section~\ref{sec:exp} identifies the single NVIDIA H100 inference setting. Appendix~\ref{app:efficiency_activation} reports the per-stage latency breakdown, the WISER operating points under the same hardware, and the 17.5\,GB peak GPU memory of the optional reranker.
\par
\end{samepage}
    
\begin{samepage}
\item {\bf Code of ethics}
    \item[] Question: Does the research conducted in the paper conform, in every respect, with the NeurIPS Code of Ethics \url{https://neurips.cc/public/EthicsGuidelines}?
    \item[] Answer: \answerYes{}
    \item[] Justification: The work evaluates retrieval on existing benchmarks without recruiting human participants. Appendix~\ref{app:broader_impacts} discusses privacy, bias, and misuse concerns and appropriate deployment precautions.
\par
\end{samepage}

\begin{samepage}
\item {\bf Broader impacts}
    \item[] Question: Does the paper discuss both potential positive societal impacts and negative societal impacts of the work performed?
    \item[] Answer: \answerYes{}
    \item[] Justification: Appendix~\ref{app:broader_impacts} discusses possible uses in visual search and image archives, along with risks involving privacy, surveillance, and model bias.
\par
\end{samepage}
    
\begin{samepage}
\item {\bf Safeguards}
    \item[] Question: Does the paper describe safeguards that have been put in place for responsible release of data or models that have a high risk for misuse (e.g., pre-trained language models, image generators, or scraped datasets)?
    \item[] Answer: \answerNA{}
    \item[] Justification: The paper does not release a new pretrained model, image generator, or scraped dataset. GenSkill uses an existing generator for retrieval hypotheses; potential deployment risks are discussed in Appendix~\ref{app:broader_impacts}.
\par
\end{samepage}

\begin{samepage}
\item {\bf Licenses for existing assets}
    \item[] Question: Are the creators or original owners of assets (e.g., code, data, models), used in the paper, properly credited and are the license and terms of use explicitly mentioned and properly respected?
    \item[] Answer: \answerYes{}
    \item[] Justification: All datasets, pretrained models, and baseline methods are cited, and each is used for non-commercial research under the license or terms published by its creators. OpenCLIP is released under the MIT license and Qwen3-VL under Apache-2.0; FLUX.1 Kontext and SDXL-Turbo are used under their non-commercial model licenses; GPT-4o, GPT-image-1, and Claude models are accessed through their providers' API terms.
\par
\end{samepage}

\begin{samepage}
\item {\bf New assets}
    \item[] Question: Are new assets introduced in the paper well documented and is the documentation provided alongside the assets?
    \item[] Answer: \answerYes{}
    \item[] Justification: The released code at \url{https://github.com/Pter61/skillcir} is documented with a README and an MIT license. Appendices~\ref{app:impl}, \ref{app:planner_prompt}, and~\ref{app:repro} describe the configuration, prompts, and cache conventions.
\par
\end{samepage}

\begin{samepage}
\item {\bf Crowdsourcing and research with human subjects}
    \item[] Question: For crowdsourcing experiments and research with human subjects, does the paper include the full text of instructions given to participants and screenshots, if applicable, as well as details about compensation (if any)? 
    \item[] Answer: \answerNA{}
    \item[] Justification: The paper reports no crowdsourcing or participant study. The annotation quality checks described in Appendix~\ref{app:planner_diagnostic} were performed by the authors.
\par
\end{samepage}

\begin{samepage}
\item {\bf Institutional review board (IRB) approvals or equivalent for research with human subjects}
    \item[] Question: Does the paper describe potential risks incurred by study participants, whether such risks were disclosed to the subjects, and whether Institutional Review Board (IRB) approvals (or an equivalent approval/review based on the requirements of your country or institution) were obtained?
    \item[] Answer: \answerNA{}
    \item[] Justification: The paper reports no human-subject experiment or recruitment of study participants.
\par
\end{samepage}

\begin{samepage}
\item {\bf Declaration of LLM usage}
    \item[] Question: Does the paper describe the usage of LLMs if it is an important, original, or non-standard component of the core methods in this research? Note that if the LLM is used only for writing, editing, or formatting purposes and does \emph{not} impact the core methodology, scientific rigor, or originality of the research, declaration is not required.
    %this research? 
    \item[] Answer: \answerYes{}
    \item[] Justification: Sections~\ref{sec:skillpool} and~\ref{sec:planner} describe GPT-4o-assisted intent taxonomy construction, labeling, target descriptions, and skill selection. Appendix~\ref{app:planner_diagnostic} describes model-assisted diagnostic annotation, while Appendices~\ref{app:impl} and~\ref{app:planner_prompt} document model substitutions and prompts; GenSkill uses GPT-image-1 for visual hypotheses.
\par
\end{samepage}

\end{enumerate}
\end{document}